\documentclass[11pt,letterpaper]{article}
\usepackage[letterpaper,textwidth=456bp,top=64bp,bottom=68bp,footskip=34bp]{geometry}
\usepackage[T1]{fontenc}
\usepackage{amsmath,amsthm}
\usepackage{newtxtext,newtxmath}
\usepackage{microtype,booktabs,graphicx,needspace,placeins}
\usepackage[unicode,hidelinks,bookmarksopen=false,bookmarksnumbered=true]{hyperref}
\usepackage{bookmark}
\hypersetup{
  pdftitle={Can a Discovery Improve the Next Improver?},
  pdfauthor={William Xu},
  pdfsubject={Machine learning, teaching and the evaluation of recursive self-improvement}
}

\title{Can a Discovery Improve the Next Improver?}
\author{William Xu}
\date{December 2026}
\makeatletter
\renewcommand{\maketitle}{%
  \begingroup
    \centering\setlength{\parskip}{0pt}
    \vspace*{1bp}
    {\fontsize{20bp}{24bp}\selectfont\bfseries\@title\par}
    \vspace{13bp}
    {\fontsize{12bp}{15bp}\selectfont\@author\par}
    \vspace{1bp}
    {\fontsize{10.5bp}{14bp}\selectfont Orchardum\\%
     \href{mailto:williamxu@orchardum.com}{williamxu@orchardum.com}\\[2bp]\@date\par}
  \endgroup\vspace{8bp}}
\renewcommand{\@seccntformat}[1]{%
  \csname the#1\endcsname\ifnum\pdfstrcmp{#1}{section}=0.\fi\hspace{0.28em}}
\renewcommand\section{\@startsection{section}{1}{\z@}%
  {-6.4bp plus -1.4bp minus -0.5bp}{0.65bp plus 0.5bp}%
  {\normalfont\fontsize{14bp}{17bp}\selectfont\bfseries\raggedright}}
\renewcommand\subsection{\@startsection{subsection}{2}{\z@}%
  {-3.4bp plus -1bp minus -0.4bp}{0.4bp plus 0.5bp}%
  {\normalfont\fontsize{11.7bp}{14.5bp}\selectfont\bfseries\raggedright}}
\renewcommand\subsubsection{\@startsection{subsubsection}{3}{\z@}%
  {-3.2bp plus -0.4bp minus -0.2bp}{0.4bp plus 0.5bp}%
  {\normalfont\normalsize\bfseries\raggedright}}
\long\def\@makecaption#1#2{%
  \vskip\abovecaptionskip
  \begingroup\small
    \setbox\@tempboxa\hbox{\textbf{#1.}\enspace #2}%
    \ifdim\wd\@tempboxa>\hsize
      \noindent\textbf{#1.}\enspace #2\par
    \else
      \hbox to\hsize{\hfil\box\@tempboxa\hfil}%
    \fi
  \endgroup\vskip\belowcaptionskip}
\makeatother
\makeatletter
\renewcommand\normalsize{%
  \@setfontsize\normalsize{11bp}{14.5bp}%
  \abovedisplayskip 8bp plus 1bp minus 3bp
  \abovedisplayshortskip 3bp plus 1bp
  \belowdisplayshortskip 5bp plus 2bp minus 1bp
  \belowdisplayskip \abovedisplayskip
  \let\@listi\@listI}
\makeatother
\normalsize
\newtheorem{proposition}{Proposition}

\newtheorem{theorem}{Theorem}

\newcommand{\E}{\mathbb E}
\newcommand{\PP}{\mathbb P}
\newcommand{\one}{\mathbf 1}
\newcommand{\TV}{\operatorname{TV}}

\newcommand{\note}[1]{\par\noindent\textit{#1.}\enspace}
\newcommand{\supp}[1]{\needspace{5\baselineskip}\section{#1}}
\begin{document}
\pdfbookmark[1]{Title and abstract}{front}
\maketitle
\begingroup
{\fontsize{11.7bp}{15bp}\selectfont\textbf{Abstract}\par}
\setlength{\parskip}{5bp}
\fontsize{10.8bp}{14.3bp}\selectfont
\noindent A discovery can change what a learner knows. Can it also change how the next learner makes discoveries? We study what teaching gains can tell us about recursive self-improvement. In a synthetic experiment, one teacher trains a second, who in turn trains a third. Allowing the first teacher to retain successful revisions raises the mean score of the third teacher's pupils by 0.000356 relative to discarding all revisions. In 44 of 48 independent training blocks, all three pupil gains and the gain in lifetime net value exceed prespecified thresholds. In a retrospective comparison, removing two corrections from the update rule preserves all 48 joint verdicts. The full rule wins 23 paired comparisons on the terminal score and loses 25. Losing just three pairings permits a reconstruction with 25 wins while preserving all gains and verdicts. Given both lists of gains and agreement on all verdicts, but no pairings, any win count from 4 to 41 is possible. We then ask what learners can verify for themselves when the underlying law is unknown. In a finite model, even perfect prediction along one trajectory leaves room for better probability forecasts on a fresh start. A separate model quantifies when gathering evidence to guide future teaching pays for itself. The experiment establishes a teaching benefit across two transfers. Whether a particular discovery improves a successor's ability to devise methods remains open.\par
\endgroup

\section{Introduction}
If we gave an AI all of Newton's discoveries, would it inherit his capacity to discover?

In the story of Newton's apple, a familiar observation prompts an unfamiliar question. Could the force that draws the apple to Earth also govern the motion of the Moon? We can pass on the law of gravitation, the observations that bear on it and even the steps of an argument. We still have to find out what the learner will do when it encounters a phenomenon for which we have no explanation.

\begin{figure}[!htb]
\centering
\includegraphics[width=\linewidth]{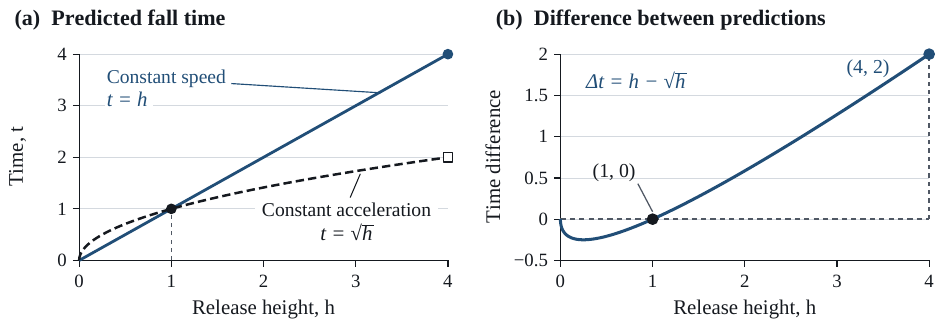}
\caption{Two models of a falling apple in normalized units. (a) Constant speed gives $t=h$ and constant acceleration from rest gives $t=\sqrt{h}$. (b) The predicted times coincide at $h=1$ and differ by two units at $h=4$. The experimenter supplies both models and the alternative height.}\label{fig:apple}
\end{figure}

Consider a simpler experiment. Two models predict exactly the same fall time for an apple released at a particular height. A thousand precise measurements there would leave the models indistinguishable. A single measurement at a different positive height could separate them (Figure~\ref{fig:apple}). One student learns the fall time. Another learns why the observer changed the height. When handed an unfamiliar spring, can either student design a test that distinguishes two explanations of its motion? Can that student teach someone else to do so?

We study the last question through teaching. An \emph{improver} is a system that can change how another learner performs. If the recipient is itself a teacher, we can evaluate the change by observing how well its pupils perform on fresh tasks. The central difficulty is attribution. A measurement, a method and a better way to devise methods can all raise the same pupil score.

\needspace{7\baselineskip}
Our main experiment, Study O, follows two transfers, from A to B and from B to C. We compare the pupils of all three teachers under different policies for retaining A's revisions. The benefit reaches C's pupils on average. Yet a simpler rule passes the evaluation in exactly the same training blocks. This coincidence motivates two further questions about evidence.

\par\noindent\textit{What must an evaluation preserve?}\enspace 
We measure how well a reader of the archive can identify the rule that produced an outcome. We then give the reader both lists of exact gains and ask how often one rule outperformed the other. A missing link between records can matter more than another decimal place. Sections~\ref{sec:archive} and~\ref{sec:lineage} give sharp bounds and show which interventions must be recorded together.

\par\noindent\textit{How can a learner test a revision when the answer is unknown?}\enspace
Two forecasts can be tested against the same fresh observation. Section~\ref{sec:inquiry} shows why changing the initial conditions can reveal a gain that perfect prediction on the original trajectory conceals. We then ask when the evidence is worth its cost and how its value can disappear.

These questions connect two hypotheses. \emph{Divergent self-improvement} (DSI) expands the range of questions a learner can reliably investigate. \emph{Recursive self-improvement} (RSI) improves its ability to produce further improvements. Curiosity could connect them if learners seek evidence that helps them revise how they investigate. We test specific consequences of acquiring and retaining evidence. The origin of the motivation remains open.

\section{What reaches the next two teachers?}\label{sec:teach}
\subsection{What a pupil score measures}

We distinguish the effect of a method on a learner's performance from its effect on the learner's ability to teach. Let $m$ be a method, $x$ a new recipient and $P(m,x)$ the result of applying a specified teaching procedure with a fixed allocation of training resources. We use \emph{service} to denote the task score $s(x)$ that a learner obtains on subsequent evaluations. For draws from specified populations, define
\[
 V(m)=\E[s(P(m,X))-s(X)-c_1],\qquad
 R(m)=\E[V(P(m,M))-V(M)-c_2].
\]
The first quantity measures the expected net gain in a pupil's score. In the second, the recipient $M$ is itself a teacher, and the outcome is the change in its expected teaching value. Each evaluation of $V$ uses fresh recipients drawn independently of selection from the same distribution. Each cost $c_i$ covers only the corresponding operation, expressed in common score units over a specified horizon.

A larger gain can reflect a lower baseline, so absolute scores are also informative. Comparing $R$ across parent states measures how the value of producing an improved teacher changes. Baselines cancel only if the corresponding distributions and cost allocations match. Even then, a more informative record alone can raise this value.

\note{Components and interventions} We distinguish the record of observations, a reusable procedure, the rule that updates it and the mechanism that generates updates. This distinction is testable when we can replace one component on inputs within its support and specify which other variables may respond. We call an evidence-dependent revision a discovery if it survives an independent test on a prespecified target. Attributing a subsequent gain to that discovery requires isolating the revision from the rest of the learner's history.

A fixed interpreter can execute a genuinely revised rule \cite{priorIrie}. Conversely, for a finite decision tree with finitely encoded histories and actions, a fixed table can represent every conditional action distribution. Thus, no finite record of these observations can rule out every fixed program.

\note{Outcomes and costs} In Study O, $W$, $S$ and $T$ denote the scores of new pupils taught by A, B and C, respectively. After B trains C, $T$ measures the unadjusted performance of C's pupils. Both inherited information and subsequent observations can affect $T$. The lifetime net outcome accounts separately for the cost of research. A difference in $T$ alone cannot identify a rule-specific change in $R$. Such a test requires transferring the rule across matched knowledge states while holding the recipient distribution, information access and resources fixed. For a prespecified horizon of $H$ services, the per-service contrast is $\Delta R-\Delta C_{\rm acq}/H$, where $\Delta C_{\rm acq}$ includes only acquisition costs omitted from the operating fees in $R$.

\subsection{Experimental design and unit of inference}\label{studyO}
\noindent In Study O, our primary experiment, teacher A trains a new teacher B, who in turn trains C. We measure each teacher's effectiveness by evaluating its pupils on fresh tasks.
\begin{figure}[!htb]
\centering
\includegraphics[width=\linewidth]{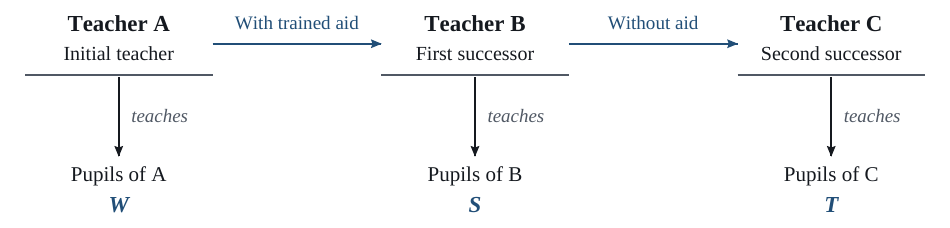}
\caption{Two teaching transfers in Study O. A trains B with a fitted neural aid. B trains C without it. Vertical arrows indicate separate evaluations of each teacher on fresh pupils. $W$, $S$ and $T$ denote their respective mean scores.}\label{fig:lineage}
\end{figure}

At each of eight successive stations, A can revise the four coefficients it uses to teach. Its instrument distorts two measurement channels. Trials measure how candidate edits affect pupils, and an independent comparison permits adoption only if the teaching advantage exceeds 0.00025. A then teaches a fresh class.

Under the \emph{cold} policy, A conducts the comparisons but discards every edit and pays no research charge. Under the \emph{developed} policy, A can retain successful edits and pays for every trial, including rejected proposals. The intervention thus changes the acceptance policy, subsequent state, available evidence and costs together. It cannot isolate the effect of any single discovery.

When training B, both versions of A have access to the same fitted neural aid to direct a measurement and decode the result. Training the aid on mature examples may favor inputs from that distribution. B retains its own instrument and trains C without the aid. Each teacher's pupil score equals one minus half the mean summed squared error across two outputs. Because the three classrooms evaluate different operations, their absolute scores do not trace a single learning curve.

\note{Sampling and inference} The independent unit of inference is the training block. Each of the 48 blocks corresponds to a separate fit trained on a bank of 384 lifetimes. Both policies then face 192 new paired parents with four matched classroom draws per parent. We average over draws within each parent and then over parents within each fit. Each parent contributes one lifetime observation. The 9,216 parents and 36,864 chains per arm improve precision within blocks, but share fitted components. Statistical inference therefore uses 48 independent observations.

\subsection{Teaching outcomes across two transfers}
\noindent Pupils of all three teachers score higher on average under the developed policy. The prespecified joint criterion requires the gains in all three pupil scores and in lifetime net value to exceed their respective margins within the same block.
\begin{table}[!htb]
\centering\small

\setlength{\abovecaptionskip}{0pt}\setlength{\belowcaptionskip}{5pt}
\caption{Prespecified outcomes in Study O. Means and differences are rounded separately. The last column counts blocks in which the unrounded paired gain strictly exceeds the stated threshold.}\label{tab:means}
\renewcommand{\arraystretch}{1.13}
\begin{tabular*}{\linewidth}{@{\extracolsep{\fill}}lrrrrr@{}}
\toprule
\textbf{Outcome} & \textbf{Cold} & \textbf{Developed} & \textbf{Gain} & \textbf{Threshold} & \textbf{Blocks above}\\
\midrule
Pupils of A, $W$ & 0.932143 & 0.958594 & 0.026451 & 0.010 &48\\
Pupils of B, $S$ & 0.948275 & 0.951830 & 0.003555 & 0.001 &48\\
Pupils of C, $T$ & 0.948634 & 0.948990 & 0.000356 & 0.00010 &44\\
Lifetime net &7.457476 &7.633447 & 0.175970 & 0.080 &48\\
\bottomrule
\end{tabular*}
\end{table}

The joint criterion in Table~\ref{tab:means} holds in 44 blocks. Only the terminal margin varies in pass status across blocks. Under the null of independent, identically distributed block outcomes with pass probability at most $1/2$, the exact one-sided tail probability is $7.57\times10^{-10}$, with a critical count of 32 at level 0.025. The central 95\% exact interval for the probability of joint success is $[0.80017,0.97683]$, and the descriptive interval across fits for the mean terminal difference is $[0.000304,0.000408]$. Under this teaching procedure, the average benefit extends across two transfers.

\note{Interventions on the transferred state} Replacing the developed A's record with its initial record at the point of transfer restores both downstream means to their cold-policy values in every block. Alternatively, leaving B unedited reduces $T$ to 0.947044, a loss of 0.001946. These interventions establish the importance of access to the transferred state while leaving its origin unresolved.

\note{Individual outcomes} The terminal score falls for 3,678 of the 9,216 paired parents (39.91\%), with a maximum loss of 0.033721. Even within the 44 passing blocks, 3,324 of 8,448 parents (39.35\%) have a lower terminal score. This retrospective breakdown uses the same outcomes that determine which blocks pass. It illustrates the difference between a block mean and an individual outcome. Lifetime net value falls for 200 parents. In a separate retrospective evaluation over ordinary tasks, mean performance rises from 0.732443 to 0.881049, yet 855 parents lose more than 0.05 relative to their initial scores. The largest loss is 0.443204. When the instrument response and task amplitude both shift, the terminal advantage falls to 0.00000148.

\note{Sensitivity to costs} Lifetime net value sums mean scores at eight stations, less trial fees. The developed policy pays $10^{-5}$ per trial pupil use, or 0.0144 for 1,440 uses. The cold policy pays no fee. Holding the observed behavior fixed, the mean lifetime advantage reaches zero at a price of approximately 0.0001322 and falls to $-0.025630$ at 0.00015 (Appendix~\ref{supp:3}). The calculation excludes the costs of fitting the neural aid and evaluating downstream outcomes.

\subsection{A restricted update rule with identical pass decisions}
We call the component that writes the revision the \emph{writer}. A restricted writer disables gain compensation and steering during all eight opportunities for edits to A's own rule. The target can still change in response to feedback. The experiment retains the trials, rejection procedure, charges and neural aid used to train B. We retrospectively compare this writer with the cold policy using the four original margins.
\begin{figure}[!htb]
\centering
\includegraphics[width=\linewidth]{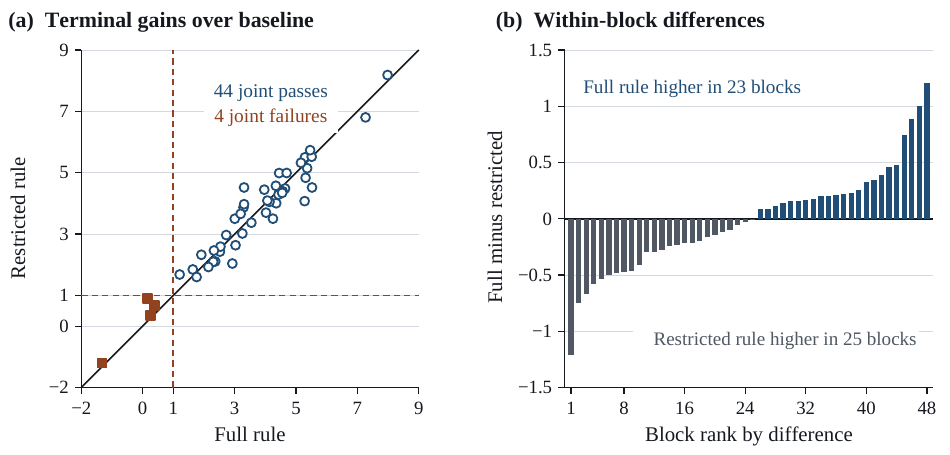}
\caption{Terminal gains in Study O, in units of $10^{-4}$. (a) Each point represents one of 48 paired training blocks. The diagonal marks equal gains. Dashed lines indicate the original threshold. Both rules clear the other three thresholds in every block. (b) Ranking the paired differences by size reveals which rule scored higher within each block.}\label{fig:paired}
\end{figure}

For the restricted writer, the mean gains in $W$, $S$, $T$ and lifetime net value are 0.026273, 0.003505, 0.000357 and 0.174678, respectively. Both rules fail on the same four training blocks, numbered 13, 34, 37 and 46 in the zero-based archive (Figure~\ref{fig:paired}). The two verdicts are paired. For $T$, the mean difference between the full and restricted writers is $-0.000000841$ with descriptive interval $[-0.00001413,0.00001245]$. The mean absolute difference is 0.000240977 across parents and 0.000035278 after averaging within fits. The full rule yields a higher $T$ in 23 blocks and a lower $T$ in 25. The study specified no equivalence margin.

Of 18 prespecified secondary tests, 11 pass Holm correction. The stronger criterion requires all ten tests in a designated subset, of which six pass. The full writer beats the restricted writer by more than 0.0001 in 18 blocks on $S$ and two on $T$. For $T$, it exceeds the birth-compensation and direct-practice alternatives by that margin in only 1 and 22 blocks, respectively. The stronger criterion therefore fails. The two corrections are unnecessary for the observed 44 primary passes.

\FloatBarrier

\clearpage
\section{What does the evaluation preserve?}\label{sec:archive}
Two questions survive the identical verdicts. Can we identify which writer produced a score? If the writer is known, can we tell which writer won within a block? The first question depends on score resolution. The second depends on links between observations.

\subsection{Program identification from thresholded outcomes}
To quantify how much information the verdicts retain, we give an observer the full lists of terminal gains relative to the cold policy, $x_i$ for the full writer and $y_i$ for the restricted writer. One of the $n=48$ fits is drawn uniformly, and the writer is selected independently with equal probability. The observer learns only whether the selected gain exceeds a common threshold $t$, with or without the block identity. Write $a_i=\one\{x_i>t\}$ and $b_i=\one\{y_i>t\}$.

\begin{proposition}\label{bit}
When the block identity is observed, the optimal probability of identifying the writer is
$\frac12+\sum_i|a_i-b_i|/(2n)$. When the identity is hidden, it is
$\frac12+|\sum_i(a_i-b_i)|/(2n)$. Maximizing over common thresholds on this archive gives $7/12$ and $53/96$, respectively.
\end{proposition}
\begin{proof}
For a known block, disagreement between the verdicts reveals the writer, whereas agreement leaves the two writers equally likely. For a hidden block, the optimal decision for each verdict selects the writer with the larger joint probability of that writer and verdict. Summing these probabilities gives the second expression. Both counts are constant between consecutive observed values. Testing each observed gain as a strict threshold and including the all-pass case gives a maximum of 8 separated pairs. The largest absolute difference in pass counts is 5. For example, $t=0.000435$ separates eight known pairs.
\end{proof}

\begin{figure}[!htb]
\centering
\includegraphics[width=0.90\linewidth]{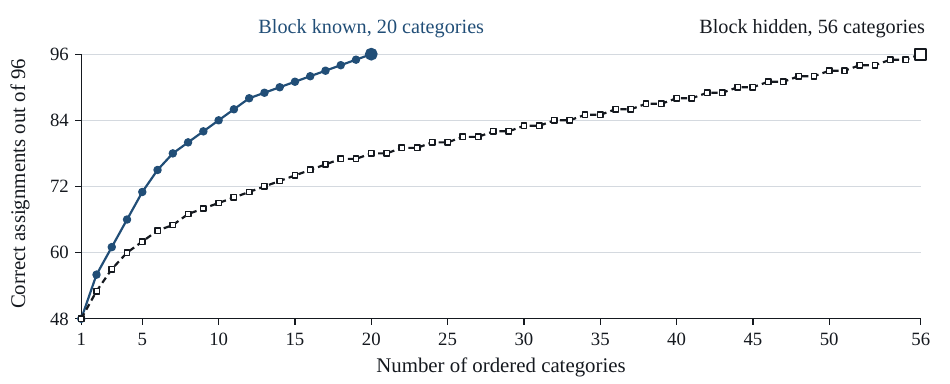}
\caption{Best identification of the writer from a common partition of the 96 terminal gains. The observer has access to the reference archive. Each curve stops at its first error-free partition.}\label{fig:archive}
\end{figure}

At the original threshold of 0.0001 both identification probabilities are one half. A different threshold at the midpoint of each pair would separate all 48 pairs. A common scale needs at least 20 ordered categories with block identity and 56 without it (Figure~\ref{fig:archive}, Appendix~\ref{ordered}). These bounds concern this archive alone. Recognizing the writer does not explain how its edits work.

\FloatBarrier
\clearpage
\subsection{How many comparisons depend on the pairing?}
We now know the writer of each record. All 96 gains $x_i,y_i$ are distinct. We subtract each block's matched cold score \emph{before} removing any links.

\noindent\textbf{A reversal with three missing links.} The full rule wins 23 times and loses 25. Keep 45 pairs intact. For the three passing blocks in Table~\ref{tab:three}, keep both sets of gains and the verdicts. Remove all pairing clues, including row order and shared baselines.

\begin{table}[!htb]
\centering\small
\setlength{\abovecaptionskip}{0pt}\setlength{\belowcaptionskip}{5pt}
\caption{Three blocks from Study O. Gains are in units of $10^{-6}$ and rounded for display. The first comparison uses the recorded pairing. The second shows one compatible reconstruction after the three links are lost.}\label{tab:three}
\renewcommand{\arraystretch}{1.13}
\begin{tabular*}{\linewidth}{@{\extracolsep{\fill}}lrrcrrc@{}}
\toprule
& & \multicolumn{2}{c}{Recorded pairing} & \multicolumn{3}{c}{Alternative pairing}\\
\cmidrule(lr){3-4}\cmidrule(l){5-7}
Block $i$ & Full $x_i$ & Restricted $y_i$ & $x_i>y_i$ & Partner $j$ & Restricted $y_j$ & $x_i>y_j$\\
\midrule
0 & 272.594 & 296.914 & No & 4 & 184.737 & Yes\\
4 & 163.556 & 184.737 & No & 6 & 818.456 & No\\
6 & 798.375 & 818.456 & No & 0 & 296.914 & Yes\\
\bottomrule
\end{tabular*}
\end{table}

The alternative pairing gives the full rule 25 wins and 23 losses. Every gain, every verdict and the mean difference are unchanged. Three is the smallest number of missing links that permits this reversal. With one missing link the match is forced. With two, interchanging partners can change the count by at most one, since the sum of the two differences is invariant and two losses cannot both become wins.

In a retrospective audit of all $\binom{48}{3}=17{,}296$ triples, 936 admit a pairing that gives the full rule a strict majority while preserving the verdicts (Appendix~\ref{links}). The count says nothing about the probability of a recording error.

\note{When all links are lost} Equal pass counts alone impose no constraint. Agreement \emph{within every block} restricts matches to pairs of passes or pairs of failures (Table~\ref{tab:matching}). Every pairing gives the same mean difference of $-0.000000841$.

\begin{table}[!htb]
\centering\small
\setlength{\abovecaptionskip}{0pt}\setlength{\belowcaptionskip}{5pt}
\caption{Number of blocks in which the full rule can outperform the restricted rule, given the retained information.}\label{tab:matching}
\renewcommand{\arraystretch}{1.13}
\begin{tabular*}{\linewidth}{@{\extracolsep{\fill}}lr@{}}
\toprule
\textbf{Information retained about the 48 blocks} & \textbf{Full rule wins}\\
\midrule
Two unpaired lists of gains & 4--43\\
Lists and agreement on all pass or fail decisions & 4--41\\
Original paired observations & 23\\
\bottomrule
\end{tabular*}
\end{table}

Every integer in each range is attainable (Appendix~\ref{links}). The bounds describe uncertainty about the pairing in this archive. Sampling uncertainty is a separate question.

Any decision based on a summary can also be made from the original observation \cite{stopBlack}. A record of all the gains can still lose information about their joint distribution.

\note{Implication for evaluation} Save the baseline, both continuous outcomes and the intervention labels under a common block identifier. Attribution also requires interventions that separate a rule from the evidence on which it acts.

\FloatBarrier

\section{Causal attribution within a lineage}\label{sec:lineage}

\subsection{Holding measurement directions or predictions fixed}\label{studyY}
Study O includes a separate intervention on evidence acquisition. The second probe can adapt to the first reading when an instrument has limited range. Replacing the command sent to the instrument lowers the score of B's pupils by 0.000542 on average. A separately trained controller that cannot see the first reading loses 0.000295. Neither comparison establishes an advantage over the analytic alternatives for C's pupils (Appendix~\ref{supp:3}).

A complementary intervention holds ordinary predictions fixed by design. In Study Writer, replacing only the component that writes an update raises a subsequent pupil's mean score by 0.008171. The effect depends on how the task separates prediction from teaching (Appendix~\ref{supp:18}). Study Y lets us ask a more demanding question. Does a learned rule still help when the measurement directions are matched and a simple alternative can use them too?

Study Y uses different agents, costs and tasks. Within each lineage, one of six recurrence laws governs motor reversals. An editor uses five coefficients to determine the size and sign of each proposed edit. During seven stages of learning it may also edit these coefficients. At transfer, it proposes five edits to a new recipient. An independent validation comparison accepts a proposal only if pupil scores improve. Each resulting editor teaches 16 ordinary students, each evaluated on 48 new requests.

\begin{figure}[!htb]
\centering
\includegraphics[width=\linewidth]{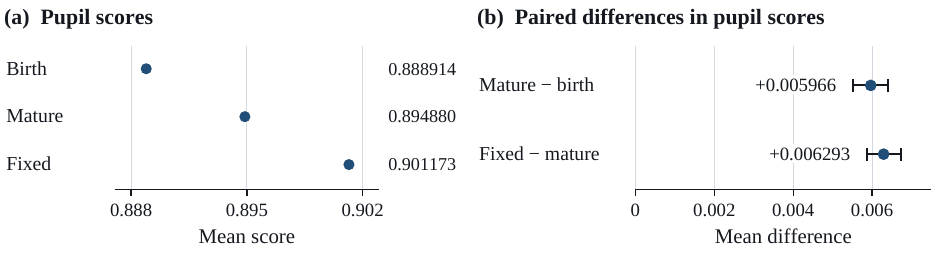}
\caption{Study Y under matched random measurement directions. (a) Mean scores of B's pupils for the initial, learned and fixed step rules. The horizontal axis is truncated. (b) Paired mean differences with pointwise 95\% intervals from resampling training blocks. Both contrasts use the same mature rule.}\label{fig:gains}
\end{figure}

With the same random axes in both conditions (Figure~\ref{fig:gains}), the mature signed step rule improves on the initial rule by 0.005966 (pointwise 95\% interval $[0.005514,0.006406]$). Mean scores improve in all 48 blocks, and 47 gains exceed 0.002. The archive nevertheless records losses for 6,411 of 17,280 sources. In a descriptive comparison, a constant step coefficient of $\tanh(1.35)$ outperforms the mature rule in every block, by 0.006293 on average $[0.005867,0.006736]$. Matching the axes still allows states, responses and acceptance histories to diverge.

The prespecified eight-part criterion holds in 37 of 48 independent blocks ($p=0.00011112$, one-sided, 0.0125 level). Each block contains 360 sources. The original lineage shows a positive mean effect across two transfers, although 7,613 of 17,280 sources incur losses. The ordinary task program is held separate, precluding a test of retention under joint pressure. Appendix~\ref{appY} gives the absolute scores, controls for opportunities to learn and full criterion. Only two of ten stronger prerequisites hold across Y and its companion study.

Study Q provides a separate test of subsequent teaching, which improves by 0.002240 over the initial state. All 48 blocks meet the seven local conditions, although performance on prior tasks declines in every lifetime. A retrospective substitution of four fixed numbers also satisfies two targeted tests. The stronger requirements fail, including two that are jointly infeasible under the original constraints (Appendix~\ref{supp:5}). Since Study Q uses a different system, its results cannot establish a missing causal link in Study O.

\subsection{Identical pupil scores and distinct teaching outcomes}
Two groups of pupils with the same score distribution can differ in how well they teach the next generation. To establish this separation, we enumerate all 16 odd Boolean rules on three signs. Each rule returns a sign and reverses its output when all inputs change sign. The four input rows beginning with $+$ are equally likely and indexed in the order $+++,\ ++-,\ +-+,\ +--$. The majority sign determines the correct answer on each row. An independently drawn service label agrees with that answer with probability $3/4$.

For each row, the teacher observes three fresh votes without seeing the row index. One vote is independent of the correct answer and equally likely to take either sign. The other two independently agree with the correct answer with probability $3/4$. The teacher's output becomes the corresponding entry in the pupil's table. The pupil then teaches a new program by the same procedure with fresh evidence.
\begin{figure}[!htb]
\centering
\includegraphics[width=\linewidth]{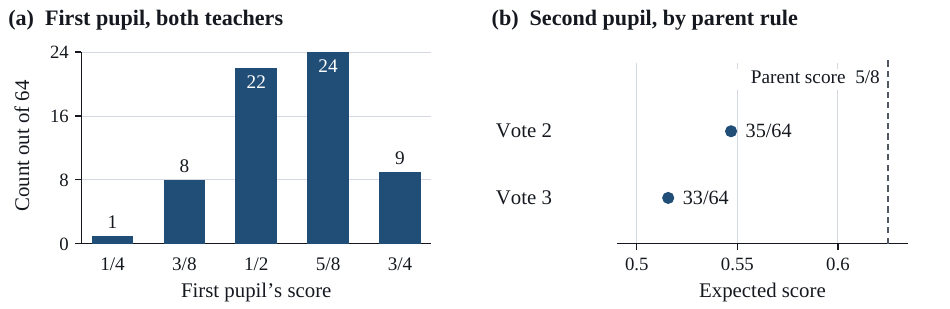}
\caption{A finite example with two equally accurate teachers. Vote 3 is uninformative on rows 0 and 1, and vote 2 on rows 2 and 3. (a) The two rules yield the same distribution of first-pupil scores. (b) Their pupils teach with different success. The dashed line marks the common parental score.}\label{fig:votes}
\end{figure}

The two parents in Figure~\ref{fig:votes} have equal service scores. Their pupils have the same score distribution but make errors on different rows. The next teaching step assigns different weights to those errors. The resulting gap of $1/32$ in expected service is the largest possible across the six balanced layouts considered here for a pair of deterministic parents with equal scores and identical first-pupil score distributions (Appendix~\ref{votes}).

Both lineages deteriorate, and reversing the layout reverses their ranking. The construction establishes a limit on what pupil scores identify. A descendant that outperforms its counterpart in another lineage can still perform worse than its own ancestor.

\par\noindent\textit{Which change reaches a new recipient?}\enspace 
In Study M, each teacher can transmit a template for generating proposed methods. In one development comparison the template changed in eight of 24 families while the delivered solutions stayed fixed. In another, a single family accounted for the entire apparent benefit of transmitting a revised scoring weight. A fixed weight achieved a higher mean score (Appendix~\ref{supp:6}). To attribute a joint effect to two successive revisions, we would need to compare both interventions within each origin.

\subsection{Joint effects within a lineage}
For a given origin, let $Y_{ij}$ denote the final net score of a fresh recipient. The indicators $i,j$ specify whether B and C, respectively, transmit their revised scoring weights. Each interruption invokes a specified fallback policy, and subsequent states and actions can respond to the intervention. We define
\[
 u=Y_{11}-Y_{01},\quad v=Y_{11}-Y_{10},\quad
 w=Y_{11}-Y_{00},\quad I=u+v-w .
\]
The first two contrasts measure the effect of each transmission when the other is enabled. The third measures their total effect, and the fourth is the additive interaction \cite{priorFactor}. Recording the joint signs of $u,v$ identifies which lineages benefit at both steps and which suffer harm. The sign of $w$ then indicates the overall direction of change. Two additive gains yield $I=0$. Conversely, if $(Y_{00},Y_{01},Y_{10},Y_{11})=(1,0.4,0.4,0.6)$, both conditional effects and $I$ are positive even though the two transmissions together reduce the score. The distinction between interaction and mechanism also arises in sufficient-cause models \cite{priorCause}. Neither interaction nor a shared benefit within a lineage suffices to establish recursive improvement.

\begin{proposition}\label{switch}
The eight marginal distributions of $Y_{ij},u,v,w,I$, even if known exactly, need not identify the fraction of origins that benefit from both transmissions.
\end{proposition}
\begin{proof}
Consider four equiprobable origins with $Y_{11}=2$, $Y_{00}=1$ and $Y_{01}=2-u,\ Y_{10}=2-v$. Each row below specifies a possible assignment of $(u,v)$ to the four origins.
\[
\begin{array}{c|rrrr}
 A&(1,1)&(-1,2)&(0,0)&(1,0)\\
 B&(0,2)&(1,0)&(-1,1)&(1,0)
\end{array}
\]
The two assignments have identical multisets of $u$, $v$ and $u+v$, so all eight marginal distributions agree. In A, both effects are positive for one origin and both are nonzero for two origins. In B, the corresponding counts are zero and one. For these integer margins, at most one origin has a sum of at least two, a necessary condition for two positive effects. The bounds on their overlap are therefore sharp. Dividing all outcomes by three places them in the unit interval.
\end{proof}

This discrete switching construction \cite{priorSwitch} shows why greater precision in marginal reports cannot recover a missing pairing key. A simulator can record the outcomes of every branch for the same origin. A randomized trial that observes one branch per person may leave the joint distribution unidentified.

\subsection{Identification under the observed interventions}
\begin{figure}[!htb]
\centering
\includegraphics[width=\linewidth]{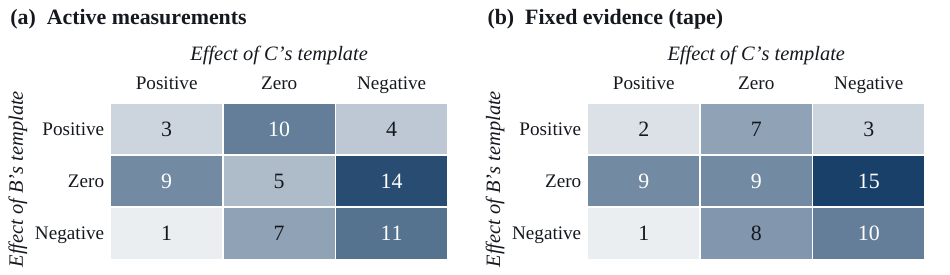}
\caption{Joint signs of the effects of B's and C's templates in Study M. Entries count the same 64 origins under (a) active measurement and (b) fixed evidence. Darker cells contain more origins. The upper-left cell in each panel counts origins that benefit from both templates.}\label{fig:overlap}
\end{figure}

The observed interventions in Study M change the ancestry of the proposal template and can therefore affect subsequent states and costs. In the original development candidate G2, $Z_{11}$ denotes the outcome under the natural sequence of templates, $Z_{01}$ the outcome when C receives A's template in place of B's, $Z_{10}$ the outcome when C's contribution is bypassed, and $Z_{00}$ the outcome when only A's template is used. We use separate notation because these interventions do not manipulate the two scoring weights. Table~\ref{tab:template} reports the corresponding contrasts and Figure~\ref{fig:overlap} shows their joint signs.
\begin{table}[!htb]
\centering\small
\setlength{\abovecaptionskip}{0pt}\setlength{\belowcaptionskip}{5pt}
\caption{Terminal net scores and contrasts under template substitutions in Study M. Both modes use the same 64 development origins. Ties are determined before rounding.}\label{tab:template}
\renewcommand{\arraystretch}{1.13}
\begin{tabular*}{0.94\linewidth}{@{\extracolsep{\fill}}lrrrr@{}}
\toprule
\textbf{Mode} & $Z_{11}$ & $Z_{01}$ & $Z_{10}$ & $Z_{00}$\\
\midrule
Active &0.728839&0.744585&0.746531&0.740342\\
Tape &0.724012&0.740257&0.741437&0.734113\\
\midrule
Mode & $u_Z$ & $v_Z$ & $w_Z$ & $I_Z$\\
\midrule
Active &$-0.015747$&$-0.017692$&$-0.011504$&$-0.021935$\\
Tape &$-0.016245$&$-0.017425$&$-0.010101$&$-0.023568$\\
\bottomrule
\end{tabular*}
\end{table}

\FloatBarrier
In active mode, both effects were nonzero in 19 origins, both were beneficial in 3, and both were harmful in 11. In tape mode, which fixes the evidence used for the pilot, fitting and audit, the corresponding counts were 16, 2 and 10. In each mode at least one intervention caused harm in 37 origins. These comparisons are diagnostic and impose no additional criterion for success. Matched outcomes for the scoring-weight interventions $Y_{ij}$ were unavailable for this analysis.

In active mode, B's template helps 17 of 64 origins and C's helps 13. From those counts alone, the two groups could be disjoint or all 13 could belong to both. The joint record gives an overlap of three. This comparison concerns the transmitted template. It leaves the scoring rule that selected the template untested.

We could count those three origins because we ran four branches from each starting point. A teacher deciding whether to keep a revision may see only the pupils it actually taught. It cannot observe how those same pupils would have fared under the discarded rule. What evidence could the teacher obtain for itself?

\FloatBarrier

\section{How can a learner test its own revisions?}\label{sec:inquiry}

\subsection{Verification without known answers}
Suppose a learner has two ways to predict the outcome of an experiment. It can record both forecasts before making a fresh measurement and score them against the same outcome \cite{newDawid}. Neither the learner nor an external judge needs to know the true law. The pairing that mattered in Section~\ref{sec:archive} now guides the design of the test. The learner fixes the scoring rule in advance and keeps both forecasts linked to the observation that tests them.

This comparison works when neither forecast affects the event. A teaching rule can itself change the pupil's performance. Comparing forecasts of that performance cannot reveal how the pupil would have responded to the discarded rule. We still need a controlled intervention to attribute a teaching gain.

Consider a sequence generated by one of six equally likely laws. For lag $l=1,2,3$ and sign $s=\pm1$, the law is $x_{t+l}=sx_t$ with independent fair initial signs. The observer sees only the signs. Five observations determine the entire continuation, but even an infinite sequence permits correct identification of the law with probability at most $3/4$. For instance, a constant positive sequence is consistent with all three lags when the sign is positive.

Where can the learner still make a useful measurement? The analogue of changing the apple's release height in Figure~\ref{fig:apple} is to change the initial conditions \cite{newPearl}. Keep the law fixed and draw the initial signs independently again. The prediction target is whether the first two signs of the new sequence agree. After one record of five signs, the optimal binary decision achieves accuracy $2/3$, matching an oracle that knows the law. Yet the probability forecast still incurs excess mean squared error of $1/28$ relative to the oracle. After five positive signs, for example, the three compatible laws have posterior weights in the ratio $4:2:1$, giving a probability of agreement of $11/14$ on restart.

Draw two independent five-sign records under the same law. Forecast agreement from the first record alone ($p_1$) and from both records ($p_2$). Score both forecasts against the agreement indicator $Y$ on a third start. Expected squared loss falls from $17/84$ to $47/252$. The learner can compute $(Y-p_1)^2-(Y-p_2)^2$ without knowing the law. The expected gain is $1/63$, although a single comparison can favor either forecast.

Both forecasts are calibrated because each is a conditional mean, so $\E[Y\mid p_i]=p_i$. The second record improves forecast resolution. Accuracy for predicting agreement remains $2/3$, whereas accuracy for identifying the law rises from $3/4$ to $43/48$. At a fee of 0.02 per complete record, an optimal policy buys one record when evaluated by agreement accuracy and an average of $97/48$ when evaluated by squared loss (Appendices~\ref{restart}--\ref{supp:23}).

This example isolates a distinction that matters for Study O. The learner can test for a gain without knowing the law, yet the inference rule is fixed. The gain comes entirely from new evidence. Testing whether the rule itself improved would require comparing rules on the same evidence.

The ability to change the initial conditions matters. If two laws induce the same distribution of histories under every permitted policy, every score computed from the history has the same distribution under both laws. A learner that grades its own forecasts faces the same limit.

\subsection{The cost of acquiring evidence}
How long must a teacher use a test to justify the cost of checking its reliability? Consider a separate model. Only one of two vote positions is informative during teaching. Before each deployment, the learner can purchase a pilot observation to help choose a position. A persistent but unknown law determines whether the informative position during teaching matches the one in the pilot. Historical records can therefore guide the decision to follow the pilot, disregard it or choose the opposite position.

\begin{figure}[!htb]
\centering
\includegraphics[width=\linewidth]{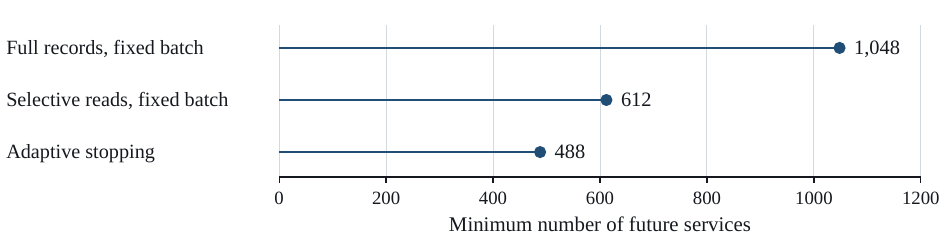}
\caption{Minimum number of future services required for strictly positive expected net gain. The two fixed-batch policies read either all fields or a subset that preserves the likelihood ratio. The third policy allows interleaved reads and adaptive stopping with finite expected cost.}\label{fig:price}
\end{figure}

Reading one field costs $1/4096$ of a service unit. Before committing to a policy for $T$ future services, the learner may inspect pairs of historical records, with three fields per record. Once deployment begins, service outcomes provide no updates to the learner's belief about the law. The reference policy always uses a fixed vote and incurs no information costs. Appendix~\ref{price} specifies the model and derives the thresholds in Figure~\ref{fig:price}.

\needspace{4\baselineskip}
At the stated prices and prior, the shortest profitable horizon falls from 1,048 future services with complete records to 612 with selective reading and 488 with adaptive stopping. The number of historical observations is a separate quantity.

At 800 future services and a fixed batch of 160 pairs, selective reading preserves the exact likelihood ratio and raises expected surplus from $-0.055457$ to $+0.042199$. At the same horizon, adaptive stopping with no limit on the number of pairs yields $+0.185508$ in expectation and inspects 488.24 pairs on average. At the shortest profitable horizon of 488 services, the optimal policy inspects about 237 pairs on average for an expected surplus of only 0.000262. The realized cost has no fixed upper bound. The model assigns no cost to computation, delay or storage.

Researchers specified the observations, available actions and all three policies. Whether a learner could devise a profitable test on its own remains open.

\subsection{When an observation stops being useful}
The preceding calculation assumes that the relation between the pilot and teaching persists. Study Geometry illustrates the risk of trusting evidence after such a relation breaks. The learner predicts the mean squared reading on a specified route tomorrow without seeing the hidden class. Every route of four or fewer moves has the same observation law under all hidden states. A fifth move permits an informative measurement (Appendix~\ref{supp:24}). On 6,144 development layouts, a supplied planner uses 32 exposures on a route of its choice. When the hidden state persists, the planner reduces squared prediction error by 0.018335 relative to always predicting one, before fees. If the state is redrawn independently, the same policy increases error by 0.018109.

Allowing the planner to choose whether and how much to measure can make investigation profitable after fees (Appendix~\ref{affine}, Figure~\ref{fig:paid}). Tomorrow's measurements let the learner check today's forecast without ever learning the class. The harder question for a teacher is whether its pupil can recognize when yesterday's test has lost its value and devise one that works under the new conditions.

\FloatBarrier

\section{Discussion}
\subsection{Divergent and recursive self-improvement}

A successor can change what it measures without learning when the change is useful. In Study G, a learned metric changes the first successor's purchases in 27,996 of 65,536 lifetimes (Appendix~\ref{studyG}). In a separate experiment, higher local credit coincides with lower cumulative net performance (Appendix~\ref{supp:11}).

\begin{figure}[!htb]
\centering
\includegraphics[width=\linewidth]{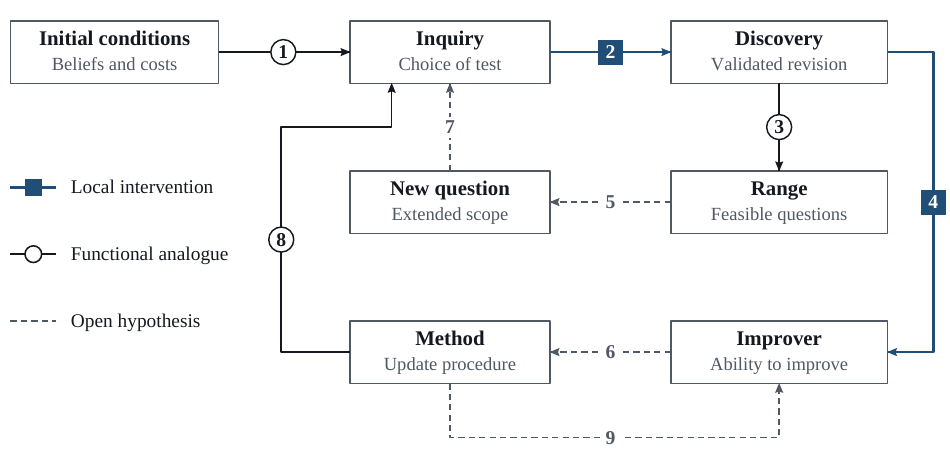}
\caption{Proposed links between inquiry and improvement. Numbers refer to the interventions and alternative explanations in Appendices~\ref{paths}--\ref{supp:2}. Squares mark controlled local comparisons, circles mark functional analogues and dashed arrows denote untested or unresolved claims. An intervention on path 4 can change the transferred state without isolating the contribution of a particular discovery.}\label{fig:questions}
\end{figure}

Study O finds a benefit for successors' pupils. Study Y isolates the contribution of a learned step rule under matched measurement directions. Figure~\ref{fig:questions} separates nine transitions. Testing them in different systems leaves open whether they can occur together in one learner.

\note{Divergent self-improvement} At a fixed cost and reliability standard, a learner's range is the set of question families for which it can design an informative test and obtain a validated answer. The proposed cycle follows paths 2, 3, 5 and 7. The evidence on path 3 concerns choices within a fixed set of measurements. Adding an option at the experimenter's discretion leaves open whether the learner can formulate a previously inaccessible question on its own (path 5). A test of range expansion would have to track both the families gained and those lost.

\note{Curiosity and the value of inquiry} Paths 2, 4, 6 and 8 describe how evidence could influence the design of later experiments. Path 1 supplies the learner's prior knowledge and costs. One way to test the proposed connection is to vary the future usefulness of information while holding immediate reward fixed and allowing the learner to decline a costly measurement. Study O shows that adjusting a supplied probe can improve outcomes. A separate planner gains by revising only its final query (Appendix~\ref{supp:19}). These results identify a benefit of adaptive measurement. They leave both the learner's motivation and the contribution of knowledge transferred along path 4 unresolved.

\note{Recursive self-improvement} Paths 6 and 9 ask whether an improver produces a method that, in turn, enhances the ability to produce better methods. On path 6, we have yet to establish that a learner can devise a superior method outside the supplied set. On path 9, we lack the paired interventions needed to attribute any further improvement to that method.

Verification connects all three lines of inquiry. Can a learner design a test that could overturn its judgment, decide when to run it and teach a successor to question the test itself? We hypothesize that the ability to revise a test confers a larger benefit when the conditions that made it reliable change.

\subsection{Related work}
Teaching policies can transfer to new learners \cite{priorFan}, and models of teaching with internal states account for how learners will adapt later \cite{priorInner}. Iterated distillation can produce stronger descendants \cite{priorBorn}. Even networks that initially compute the same function can follow different optimization trajectories \cite{priorPath}. Kim et al.\ \cite{newMeta} study recursion over inputs to a fixed operation. We ask which changes in the teaching process retain their effect when transferred to a common recipient.

This distinction also arises in meta-learning. A favorable initialization \cite{init} and a learned optimizer \cite{opt} can both improve performance after training. We therefore distinguish the state a recipient inherits from the rule that acts on it. Similarly, prediction-error rewards \cite{pathak} and curricula based on learning progress \cite{cur} offer mechanisms for directing exploration. The positive value of inquiry in our model is compatible with either mechanism and does not identify which, if any, the learner uses.

Recent work separates gains in a product from gains in the process that produced it. Chen et al.\ \cite{priorChen} examine the evidence reported for each in a sample of preprints. Surina et al.\ \cite{newSurina} compare earlier and later editors on common targets. Ma et al.\ \cite{priorMa} trace the timing, cost and transfer of repairs in embodied agents. Lu et al.\ \cite{priorLu} find that a creator's ability to improve search agents can fluctuate across generations. Zhao and Ou \cite{priorZhao} compare self-application with a fixed procedure that retains state under a matched budget.

Our question is what an evaluator could still infer after the experiment if some of the records were discarded. The matching bounds in Section~\ref{sec:archive} specialize existing results on ordinal comparisons with fixed marginals \cite{pairBounds}. Study O lets us compare these bounds with the actual pairing and measure how many links have to be lost for a majority reversal. The four-branch construction in Section~\ref{sec:lineage} shows how the same issue affects attribution to successive revisions.

Our analysis of costly evidence builds on the comparison of experiments \cite{stopBlack}, sequential testing \cite{stopWW}, dynamic programming \cite{stopBell}, active sensing \cite{stopActive} and nonmyopic information value \cite{stopPlan}. We derive a lower bound on the cost of reading individual fields that remains valid when the observer interleaves partial records. A likelihood-ratio stopping boundary alone does not establish this cost bound. We make no general claim of priority.

\subsection{What would establish improvement of the mechanism?}

The first teacher's experience benefits its successors' pupils on average. The contribution of any one discovery remains unknown. In Study O, a fixed correction rule can calibrate a changing record through validation, with a shared aid trained on mature examples assisting the first transfer. In Study Y, a fixed large step outperforms the learned step rule. These alternatives limit the interpretation of the two experiments without implying that calibration suffices in other settings.

\note{An evidential criterion for finite recursion (L4)} We propose a sufficient criterion relative to a specified set of interventions and competing programs. The design first fixes each competitor's access to memory, measurements and computation time. After a controlled opportunity for discovery, the experimenter transfers only the candidate revision to recipients with matched records and tests whether the successor can make further improvements in the donor's absence. The experimenter then repeats this test after the successor's own revision, preserving the original pairings across both stages. The criterion requires positive absolute net performance, retention of prior abilities and superiority to the registered alternatives. It also requires tests that interrupt and restore the proposed causal pathway. A claim of sustained growth would require longer follow-up.

We propose a test with two defects that yield identical initial scores but opposite responses to a diagnostic probe. A feasibility check would first establish whether a positive net advantage over the strongest allowed replay, fixed-schedule and copying controls is possible. Random assignment would determine which subjects receive the informative probe and which receive an equally costly uninformative probe. Each admissible record would be evaluated under both the original and revised update rules, balancing recipient characteristics, access to assistance and opportunities to act. The record would include the evidence actually obtained and the computational cost of each branch.

The decoder would have no access to proposal identifiers. Record lengths would be balanced, and the replay budget would allow a lookup strategy to compete. After A withdraws, B would encounter a previously unseen defect that requires a change in experimental design. Independent interventions on whether B and C transmit their revisions would produce four branches for each origin. Evaluation would use fresh recipients under every branch. The primary outcome at each transfer would be the paired change in $R$ on a common set of new recipients, net of the incremental diagnostic cost.

In a separate test of the hypothesis in Section~6.1, we would randomly assign settings in which the original probe either retains or loses its predictive value, holding initial scores equal. Each successor would face an undisclosed defect and could design a probe within a common budget or decline to measure. Before seeing audit outcomes, it would record the test it chose, its forecast of the net gain in $R$ from retaining the revision and its decision to retain or reject it.

Using a prespecified criterion, an independent evaluator would compare both rules on matched fresh recipients even when the successor rejected the revision. We could then check the forecast against the paired gain in $R$. To test whether the successor learned to revise its diagnostic procedure, we would compare transfer of that procedure with transfer of the original one, holding the inherited evidence fixed. The hypothesis predicts a larger advantage for the revised procedure when the original probe loses its value.

The protocol would include restoration of the revised rule and sham edits. It would record absolute scores, performance on earlier tasks, all fees and the joint signs of the effects. Practical margins, error control, the number of independent origins and statistical power would be specified in advance. A rule-specific gain on held-out defects that disappears under targeted interruption and returns under restoration at both transfers would count against the stated alternatives. A sufficiently powered demonstration of equivalence to replay or a fixed competitor would weaken that attribution. An imprecise result would leave the question open. We have yet to run these tests.

Return to Newton's apple. A student learns why an investigator dropped it from a second height. Now give the student a spring for which two theories agree on every measurement so far. Even if the teacher has no answer, the student can find where the predictions differ and make a measurement. Can the student's own pupil devise a better test when the familiar one fails? To learn what the first discovery made possible, we must follow the next investigator.

\clearpage
\appendix
\renewcommand\thesection{S\arabic{section}}
\renewcommand\theHsection{supp.\arabic{section}}

\makeatletter
\renewcommand\section{\@startsection{section}{1}{\z@}%
  {-4.5bp plus -1bp minus -0.4bp}{0.4bp plus 0.5bp}%
  {\normalfont\fontsize{11.7bp}{14.5bp}\selectfont\bfseries\raggedright}}
\makeatother
\bookmarksetup{startatroot}
\pdfbookmark[1]{Supplementary material}{supp}
\makeatletter\def\toclevel@section{2}\def\toclevel@subsection{3}\makeatother
\begin{center}{\Large\bfseries Supplementary material}\end{center}

Table~\ref{tab:studies} locates four complementary interventions. They use different agents, tasks and scoring units. A gain can be compared with its own control. Magnitudes across studies have no common scale.

\begin{table}[!htb]
\centering\small
\setlength{\abovecaptionskip}{0pt}\setlength{\belowcaptionskip}{5pt}
\caption{Principal experimental comparisons. Outcomes are measured on study-specific scales.}\label{tab:studies}
\renewcommand{\arraystretch}{1.13}
\begin{tabular*}{\linewidth}{@{\extracolsep{\fill}}lllr@{}}
\toprule
\textbf{Study} & \textbf{Comparison} & \textbf{Measured outcome} & \textbf{Section}\\
\midrule

O & Retain or discard revisions & Pupils of three teachers & \ref{studyO}\\
Y & Compare matched step rules & New teacher's pupil scores & \ref{studyY}\\
G & Retain or reset a learned metric & Purchases and net value & \ref{studyG}\\
Writer & Replace writer at fixed reader & Second pupil's service & \ref{studyWriter}\\

\bottomrule
\end{tabular*}
\end{table}

\supp{Evidence for the nine research paths}\label{supp:1}\label{paths}
Figure~\ref{fig:questions} locates each intervention along a proposed research path. Each entry states the comparison, identifies a competing explanation and describes a test that could distinguish the two. The evidence grade applies only to the stated contrast. The three loops remain hypotheses, and we do not propagate probabilities along their paths. Studies O, S and Y used primary criteria fixed before evaluation. In O, testing the restricted writer against cold and analyzing the archive were retrospective. Study Q resumed after an interruption. We treat all other numerical results as developmental or retrospective unless explicitly identified as mathematical constructions.

\note{1. Knowledge and cost to inquiry $\cdot$ analogue}
In Study Geometry, the planner knows the prices, route coordinates and deployment law. Relative to a compulsory 32 measurements, choosing what to measure and when to abstain improves forecasts net of fees across 48 blocks of layouts. A fixed optimizer suffices for this gain. A further test would expose an uninformed learner to an unannounced change in persistence and compare its performance with that of a matched recalibration procedure.

\note{2. Inquiry to discovery $\cdot$ local control}
In Study O, mean service for B's pupils across 48 fits declines both when we replace the second physical command and when we train the controller to issue it without the first reading. The command feature can itself carry information, and substitution can produce unfamiliar inputs. A factorial test could vary the physical and reported actions independently while matching the support of each.

\note{3. Discovery to range $\cdot$ analogue}
In Study G, resetting the source metric changes purchases and integrated value for fresh recipients across 65,536 paired origins. A recurrence for the moments suffices, and the experimenter supplies the measurement port. A stronger test would require reliable performance on a question family whose cost had previously exceeded a prespecified ceiling, reassess previously supported families and hold the response language fixed.

\note{4. Discovery to improver $\cdot$ partial control}
Study O resets the promotion record. Study Writer replaces the first pupil's writer while holding its reader fixed. The two studies measure outcomes for downstream pupils across 48 and 30 independent fits, respectively. In both, the transferred state can contain useful facts. Isolating the effect of a particular discovery would require matching decoded facts, training permissions, side channels and storage for executable procedures, then transferring only the revision and testing it on an unfamiliar failure.

\supp{Limits of the three proposed loops}\label{supp:2}
\note{5. Range to question $\cdot$ open}
No study varies access to a newly acquired instrument and measures whether learners independently propose questions they could not previously express. A prospective test could assign matched learners either the new instrument or its earlier equivalent and count validated questions per independent origin. Functional comparisons would exclude stored templates and paraphrases.

\note{6. Improver to method $\cdot$ open for creation}
Study Y compares the mature and birth step rules under a common random schedule. Across 48 fits, fresh pupils benefit on average from the mature rule, but a fixed step performs better still. A change in step size alone cannot establish method creation. A stronger test would require an executable method outside a prespecified library to outperform selection from that library on new defects under a specified budget.

\note{7. Question to inquiry $\cdot$ open}
We have no paired observations of this transition for questions generated by the learner. A test could randomize access to a proposed question or a matched distractor and count relevant paid tests per origin, allowing learners to abstain. Masking topic indices would prevent them from signaling which action to take.

\note{8. Method to inquiry $\cdot$ analogue}
In Study Survey, the planner revises a recipient's final probe across 30 development fits. In Study Geometry, it can choose a new route in place of repeated measurements of the target. Supplied planners can implement both strategies. A comparison of learned and fixed plans would need to match posterior states and charge for additional computation.

\note{9. Method to improver $\cdot$ open}
Bypassing templates in 64 development origins changes which ancestor supplied a template. The intervention leaves the effects of the two transfers of scoring rules unresolved. A test could evaluate each outgoing rule on the same paired origins, restore each interrupted transfer and measure subsequent independent revisions. The comparators should include full replay and fixed procedures.

\note{Limits of identification} Path 3 has yet to establish an autonomous expansion of range, a prerequisite for path 5. Path 4 lacks a comparison that holds knowledge fixed. Path 6 has yet to establish independent method creation, a prerequisite for path 9. Evidence for a later transition in a different population cannot fill these gaps.

\supp{Study O and the unit of intervention}\label{supp:3}
Each instrument channel has response $a+b\tanh(3s)+c\cos(3.25s)$ and two adjustable compensation coefficients, an intercept and a slope on $\tanh(3s)$. The initial coefficients follow a Gaussian distribution with scale 0.12. The ordinary target consists of a signed amplitude and a fixed second component of 0.5. Each pupil receives 16 learning examples and 24 evaluation examples. At each station, each of the eight probe scores and two validation scores uses 18 pupils. Trials use symmetric differences at radius 0.13, and validation uses separate evidence. The subsequent service class contains 24 pupils.

For each coordinate pair, the first slope is multiplied by 12. The discrepancy between the device response and the command determines the displacement of the second axis along the first. After clipping the scaled second slope, the unaided update adds $5/12$ times the adjusted two-component reading and clips the coefficients at $\pm1.8$. The promotion aid combines a $7$--$16$--$1$ command network with a $10$--$24$--$2$ decoder, for a total of 459 coefficients. Each of 180 training rounds uses 80 cases resampled from the training bank. Restricting the command still allows the decoder to learn from the first response.

\note{Accounting and precision} The total research charge is $8(8+2)18\cdot10^{-5}$. At zero price, the gain on the observed paths is 0.190370399, which implies a break-even price of 0.000132202 per trial use. Descriptive intervals extend $2.012$ standard errors on either side of the mean across paired blocks. The intervals for $W,S$ and lifetime net value are $[0.026112,0.026790]$, $[0.003431,0.003679]$ and $[0.173211,0.178730]$, respectively. For each prespecified test, we count strict wins and sum $\binom{48}j/2^{48}$ from the observed count through 48. For secondary tests, we compare the ordered tail probabilities with 0.025 divided by the number of tests remaining and stop at the first nonrejection.

\note{Reference dependence} When B receives another guided edit from its own state, the score in the cold condition rises by 0.006332 to 0.954608, and the score in the developed condition rises by 0.004048 to 0.955878. Ranking teachers by these increments would favor the lower starting point even though the final score remains higher in the developed condition. A separate comparison from a common starting point gives a smaller advantage of 0.000804.

\subsection{Adaptive measurement and downstream performance}\label{studyendO}
Although the two corrections can be removed without changing the 44 passes, Study O allows a separate test of whether adapting measurements during the transfer from A to B improves teaching.

A symmetric probe first estimates a slope. A second probe can mix the first axis into a different direction, with the mixture determined jointly by the instrument response and the command. The second reported slope saturates at $\pm 0.52$. A controller can use the first reading to shift the second into the usable range. The decoder receives both readings. Table~\ref{tab:probe} compares the fitted controller with four alternatives.
\begin{table}[!htb]
\centering\small
\setlength{\abovecaptionskip}{0pt}\setlength{\belowcaptionskip}{5pt}
\caption{Effect of adaptive measurement on the mean score of B's pupils. The four contrasts shown are among the 11 of 18 gated one-sided tests that pass Holm correction at level 0.025.}\label{tab:probe}
\renewcommand{\arraystretch}{1.13}
\begin{tabular*}{\linewidth}{@{\extracolsep{\fill}}lrrr@{}}
\toprule
\textbf{Comparator} & Gain in $S$ & \textbf{Blocks above 0.0001} & Adjusted $p$\\
\midrule
Command blind to first reading &0.000295018 &46&$3.76\times 10^{-11}$\\
Physical command replaced &0.000542075&48&$6.39\times 10^{-14}$\\
Adaptive analytic controller &0.000295253&47&$1.74\times 10^{-12}$\\
Zero command, analytic correction &0.000575696&48&$6.39\times 10^{-14}$\\
\bottomrule
\end{tabular*}
\end{table}

In the first comparison, a separately fitted controller chooses the command without seeing the first reading, although the decoder still receives it. In the second, only the command sent to the instrument is replaced. The decoder retains the original command feature, potentially exposing it to unfamiliar combinations of inputs. The third controller already adapts to the first reading. The comparisons establish a benefit of the fitted procedure under limited instrument range, while leaving open how much of that benefit is attributable to saturation.

For $T$, the advantages over the blind and adaptive analytic comparators are 0.000027722 and $-0.000027473$, respectively. Neither meets the test criterion. The experiment supplies an opportunity to investigate, so these contrasts cannot establish a spontaneous willingness to bear its cost. This limits what the results imply about curiosity as a route to better methods.

In a separate development experiment (Study Survey), a supplied planner could revise only the ninth measurement. At the same purchase count, mean credit for the second recipient rose by 0.007023, with additional computation (Appendix~\ref{supp:19}).

\supp{Study Y and continued learning}\label{supp:4}\label{appY}
On eight-step tasks, the motor sign follows $a_{i+\ell}=\sigma a_i$ with $\ell=1,2,3$, $\sigma=\pm1$ and equally probable initial signs. Each law contributes 60 sources per block. The service score is $1-0.0024-(\bar e+e_8)/4$, where the errors are squared residuals after each decision. The teacher sets
\[
 g_f(z,t)=\tanh\!\left(f_0+(1+tf_4)\sum_{k=1}^3 f_k z_k\right)
\]
using progress $t$ and the three most recent feedback values, initialized to zero. Probes at $w\pm.17r$ determine the direction of a move of scale $0.55g_f$, subject to a direction flip and a latent motor sign. The update clips coefficients to $[-1.5,1.5]$. On fresh paired validation examples, $\Delta$ denotes the service score of the candidate minus that of the incumbent. The teacher accepts the candidate only if $\Delta>0$ and appends $\mathrm{sign}(\Delta)\,\mathrm{sign}(g_f)$ to its feedback history even after rejection. Because the directed rule depends on $f-w$, its direction can change even when the rule is fixed.
\begin{table}[!htb]
\centering\small
\setlength{\abovecaptionskip}{0pt}\setlength{\belowcaptionskip}{5pt}
\caption{Mean pupil scores for each teacher in the mature and initial lineages of Study Y.}\label{tab:y}
\renewcommand{\arraystretch}{1.13}
\begin{tabular*}{0.94\linewidth}{@{\extracolsep{\fill}}lrrr@{}}
\toprule
\textbf{Teacher} & \textbf{Mature lineage} & \textbf{Initial lineage} & \textbf{Difference}\\
\midrule
A &0.89162162&0.87705192&0.01456970\\
B &0.89434588&0.88841763&0.00592825\\
C &0.89505747&0.89254927&0.00250820\\
\bottomrule
\end{tabular*}
\end{table}
The birth condition in Table~\ref{tab:y} still permits edits to B and C. The joint criterion requires the three paired differences to exceed $(0.005,0.002,0.001)$, the gain on common axes to exceed 0.002 and four additional net gains to exceed their respective margins. The last four comparisons evaluate A against an untouched student, B against its own initial state, C against a counterpart taught by B at birth, and A against its own birth state. After deducting $(0.484,1.285,1.285,1.799)/512$, respectively, the net gains must strictly exceed $(0.04,0.005,0.001,0.003)$. At least 33 blocks must satisfy all conditions jointly. The difference for C falls short in ten blocks and the common-axis gain falls short in one other block. Pointwise intervals use 20,000 paired block resamples.

In the separate Study S, 46 of 48 blocks satisfy the joint criterion. Mature service falls from 0.929626 at A to 0.905145 at D, while reference service rises from 0.798253 to 0.901203. Across the two studies, 13 of 35 pooled secondary tests survive Holm adjustment at 0.025.

B scores 0.002724 above a direct copy, whose score equals A's. In a post hoc calculation, deducting only the transfer cost of $1.285/512$ leaves 0.000214, with interval $[-0.000217,0.000639]$. A copy given five attempts with a large fixed gain and random axes scores 0.902408 at B and 0.903494 at C. Copying also changes the starting state. From fresh starts, the constant rule scores 0.901398 at C. Matching the number of attempts or the fees need not equalize the available evidence or computation.

\supp{Feasibility of the joint criterion}\label{supp:5}
Study Q comprises 48 blocks of 96 lives. Trial comparisons update a quadratic model of edits. Relative to birth, the mean gains in ordinary response, recipient productivity and subsequent teaching are 0.036964, 0.010581 and 0.002240, respectively. The latter two outcomes exceed their respective slot-reset controls by 0.001615 and 0.001021. Lifetime net value exceeds that of the idle control by 0.142367, and the final teaching score is 0.003151. Both the first and last targets are evaluated against a single final 24-component response.

After an interruption, the 20 completed blocks were retained and the remaining 28 continued. The first hash of the draw list dates to recovery. The records do not establish whether the next block had already started. All 48 blocks satisfy the seven-part criterion, while 2,185 of 4,608 individual lives meet all margins. Every life shows a decline in performance on the old task relative to first service. Nine of 26 tests survive Holm adjustment at 0.025. All 16 stronger prerequisites fail. In a post hoc comparison, substituting $(1,-0.22,0,0)$ in separate slots satisfies two local margins in every block. Its lifetime effect remains untested.

\begin{proposition}
Under the first service scores, eight tariffs, target pairs and controls of this archive, an update with one shared final output cannot satisfy both the stronger lifetime test and the stronger retention test.
\end{proposition}
\begin{proof}
Let the stacked old and new targets $a,b$ and the common output $w$ each have $D$ components. The loss on the old target is $\ell_a=\|w-a\|^2/(2D)$, with the analogous definition for $b$. Write $L=\|a-b\|^2/(4D)$. The triangle inequality gives $\sqrt{\ell_a}+\sqrt{\ell_b}\ge\sqrt{2L}$. If the old-task score exceeds $t=\mathrm{ret}_{\rm idle}-0.01$, the final service score is bounded above by
\[
 U=1-(\sqrt{2L}-\sqrt{1-t})_+^2.
\]
Projection onto the closed ball defined by the old-task constraint attains this bound in the closure of the feasible set. Each of the six intermediate service scores is at most one. Given the first service score $f$, the lifetime advantage over the hold control is therefore at most
$f+6+U-0.056-\mathrm{life}_{\rm hold}$.
The maximum of this bound across 48 blocks is $-0.000942884$ to nine decimal places. To check the sign exactly, let $A=1-t$, $B=1-(\mathrm{life}_{\rm hold}+0.056-f-6)$. Both quantities are nonnegative, and every row satisfies $2L-A-B>0$ and $(2L-A-B)^2>4AB$.

For Holm adjustment to reject both hypotheses, the smaller one-sided tail probability must be at most 0.0125 and the larger at most 0.025. The corresponding tests require at least 33 and 32 wins, so at least 17 blocks must satisfy both criteria. No block can do so.
\end{proof}
Changing the first response or allowing separate outputs for the two targets can remove this obstruction. The original criterion still fails, but its failure offers little evidence against an improvement confined to later learning.

\supp{Development comparisons and costs}\label{supp:6}
In Study M, each origin includes draws for three devices at A and two each at B, C and D. Each recipient starts with an editing template, a default executable rule and an empty journal for paid observations. G2 transmits no variable scoring weight. In active mode the system selects evidence and can restrict the set of labels audited. Tape mode fixes the evidence used for the pilot, fitting and audit, although service ports may still differ.

Net value per device equals accuracy over 256 requests minus
\[
 \frac{1}{256}\left(\frac{\text{port units}}{128}
 +\frac{\text{fit node visits}+\text{proposal count}}{4096}\right).
\]
We weight devices equally within each role and give each origin equal weight. To measure retention, we recompile the first device with the updated rule and retained history and compare it with its original version. This procedure permits replay. A sensitivity analysis attributes costs from all stages to the designated terminal uses.

This study examines the distinction between current performance and teaching in a separate development system. Each recipient searches over candidate trees and transmits an executable template for proposing further candidates. We test whether changing a scoring weight can alter the template while preserving the current solution, and whether transmitting the revision helps a new recipient.

We evaluated the original candidate, G2, on a separate development holdout of 64 origins in four cohorts. In active mode, the final recipient scored 0.728839 on average after costs, compared with 0.880835 for direct planning, and lost in every origin. In 19 cases, performance on the original task fell by more than $1/128$ relative to the recipient's first measurement. The original comparison charges only the final stage. Allocating the costs of all stages to the terminal service reduces the mean net score to 0.510476.

\note{The original failure} The first intervention removes the template only on entry to B and allows subsequent transfers to proceed. The second compares B's outgoing and incoming templates by transferring each to a fresh alternate C that teaches an alternate D. In both modes, each terminal gain had to exceed $1/128$, the interval from 5,000 paired resamples of origins (central 95\%) had to have a positive lower endpoint, and the mean retention loss could be at most $1/128$ (Table~\ref{tab:costs}).
\begin{table}[!htb]
\centering\small
\setlength{\abovecaptionskip}{0pt}\setlength{\belowcaptionskip}{5pt}
\caption{Net score and retention contrasts in Study M. The intervals are central 95\% intervals from paired resampling of origins.}\label{tab:costs}
\renewcommand{\arraystretch}{1.13}
\begin{tabular*}{0.94\linewidth}{@{\extracolsep{\fill}}lrrr@{}}
\toprule
\textbf{Mode and contrast} & \textbf{Net difference} & \textbf{Interval} & \textbf{Retention}\\
\midrule
Active, entry & $-0.008397$ & $[-0.024322,0.007534]$ & 0.008058\\
Tape, entry & $-0.008849$ & $[-0.024725,0.007178]$ & 0.008180\\
Active, alternate & $-0.003437$ & $[-0.017057,0.010494]$ & 0.003102\\
Tape, alternate & $-0.001498$ & $[-0.014743,0.012449]$ & 0.002125\\
\bottomrule
\end{tabular*}
\end{table}
G3 varies the relative weight of two template assessments. G4 changes which mutations receive two of six slots. Varying the incoming weight with one template held fixed cannot isolate the upstream and downstream effects of transmitting that weight. For regular D, the active contrast against clamping is 0.006848 (2 wins, 21 ties, 1 loss). At $D^*$, changing both the template and the weight yields 0.020576. Changing the weight alone yields 0.004056, with one gain of 0.097351 and 23 ties. Only this last sign count was recomputed from individual families.

\note{Extensions of the original candidate} In extension G3, we varied the ranking weight across the archived parameter settings at the alternate $C^*$ probe. In active mode, both delivered trees and the second net score remained unchanged in all 24 development families. The outgoing template changed in eight families. The aggregate records support equality of the programs delivered through this interface. They cannot establish behavioral equivalence on arbitrary tasks.

Extension G4 also transmits a scoring weight. We preserved B's outgoing template and interrupted transmission of the revised weight on entry to $C^*$. At the alternate recipient $D^*$, the mean net score in active mode fell from 0.808072 to 0.804016. A single family accounted for the entire difference, with ties in the other 23. A binary rule that transmitted one half for positive weights and zero otherwise reproduced the observed net scores. Fixing the weight at one half yielded a mean of 0.818978. Even selecting the best weight in hindsight at the archived $C^*$ probe added only about 0.00051729 to this mean. Both extensions reused development families and leave the original evaluation intact.

A changed template shows that the scoring rule influenced transmission. Its value requires a separate test on a new recipient. Even when the recipient benefits, it may simply have acquired a better rule. Whether it can generate better rules itself remains open.

\supp{Proof of the finite teaching separation}\label{supp:7}\label{votes}
For teacher $g$, let $u_i=s_i g_i$ on canonical row $i$ with majority sign $s_i$, and write $p_i=1/2+\E[u_i]/4$, $m=\sum_i p_i/4$. Pairing each vote vector with its negative cancels the contribution of disagreements between the first two votes when both are live. These votes are both correct with probability $9/16$ and both wrong with probability $1/16$. The fair third vote assigns equal probability to its two possible signs. The mean proposal sign relative to the majority is therefore $(\E u_0+\E u_1)/4=p_0+p_1-1$. When the first and third votes are live, the corresponding mean is $p_0+p_2-1$.

With optional validation, the pupil starts from the third-vote rule and adopts a proposed bit only when all $k$ fresh labels agree with it. Given the previous relative sign $v_i$, the expected updated sign is $(1-w_i)v_i+w_it_i$, where $t_i$ is the mean relative sign of the proposal. For a proposal that would reverse the previous sign, the probability of acceptance is $w_i=4^{-k}$ if that sign was correct and $(3/4)^k$ if it was wrong. In the layout of Figure~\ref{fig:votes}, let $D=p_0-p_3$, $E=p_1-p_2$. The expected pupil scores under direct writing and validation with one label are, respectively,
\[
 Q_0=\tfrac14+m/2+D/8,\qquad
 Q_1=\tfrac58+[3(4m-2+D)+E]/64.
\]

Under direct writing, the two parent rules induce rowwise probabilities of pupil correctness of $(0.75,0.75,0.5,0.5)$ and the same vector in reverse order. The number of correct rows has probability generating function $(1+3z)^2(1+z)^2/64$ in both cases. With $j$ correct rows the service score is $1/4+j/8$, so both pupils have mean score $9/16$. When these pupils teach in turn, applying $Q_0$ with $D=\pm1/8$ gives $35/64$ and $33/64$.

To establish sharpness, we enumerated the 16 sign tables, all six permutations of the balanced disconnections and all unordered pairs within each layout. Conditional on each parent, the product of the four rowwise Bernoulli generating polynomials gives the distribution of the number of correct rows. Of the 30 pairs with equal parent scores and identical first-pupil score distributions, 16 differ in the next generation, with a maximum gap of $1/32$. The enumeration uses exact rational arithmetic.

\supp{Summary statistics for the teaching channel}\label{supp:8}
For arbitrary mixtures of teachers, suppose the record contains $m$ and expectations of fixed scalar functions of the teacher. The two additional statistics $D,E$ suffice to recover $Q_0,Q_1$. Under this restriction, no single additional expectation suffices. To see why, consider three teachers, each wrong on exactly one row, respectively 0, 1 or 2. All three score $5/8$, and their output pairs are
\[
 (1/2,5/8),\quad (9/16,41/64),\quad(9/16,21/32).
\]
The determinant of the two edge vectors has magnitude $1/1024$, so mixtures of the three teachers fill a triangle. A single additional expectation is affine in the mixture weights and must take the same value at two distinct interior points. Even a nonlinear decoder cannot distinguish those points from that record. The argument does not cover arbitrary encodings or populations restricted to deterministic teachers.

Sufficiency also depends on the instrument. Consider the equal mixture of teachers wrong only on row 0 or only on row 3, and the corresponding mixture for rows 1 and 2. Both mixtures have $m=5/8,D=E=0$, yet direct writing with all votes live yields $35/64$ and $5/8$, respectively. A summary sufficient for one teaching device can therefore fail for another.

\note{Successive gains under a fixed rule} Starting with the third-vote rule, $k=1$ and the original layout, three successive writes yield the sequence
\[
 5/8\ \longrightarrow\ 41/64\ \longrightarrow\ 661/1024\
 \longrightarrow\ 10609/16384.
\]
Each write uses four items on each of four rows. At a price of $1/4096$ per item, the terminal gain after all fees is $177/16384$. The last write costs more than its gross gain, so its incremental net value is $-31/16384$. A single matched write using the first vote exceeds the final gross score by $399/16384$.

The first vote is always connected. For an odd proposal, two equally reliable live votes with equal prior probabilities for the two directions cannot exceed $3/4$ accuracy because a disagreement is uninformative. The first vote attains this bound, and validation preserves the ordering by monotonicity. This accounts for all 128 configurations checked across two layouts, 16 initial rules and four validation counts.

\supp{Program identification with ordered categories}\label{supp:9}\label{ordered}
Consider the exact terminal gains $x_i,y_i$ archived in Study O. A common ordered partition encodes each gain by whether it strictly exceeds each cut. The cut values that distinguish the two gains in row $i$ form the half-open interval
\[
              [\min(x_i,y_i),\max(x_i,y_i)).
\]
When the row is disclosed, the observer must guess between equally likely programs only for rows that no cut separates. If $k$ cuts can intersect at most $M_k$ intervals, the optimal accuracy is $(48+M_k)/96$. Figure~\ref{fig:archive} compares the two reporting conditions. Finding the fewest cuts for perfect identification is an interval piercing problem \cite{newGallai}. Maximizing the number of separated pairs for a fixed number of cuts is a partial coverage problem \cite{newHits} on ordered ranks.

\note{Certificate} At each step, the algorithm selects the remaining interval with the smallest right endpoint and places a cut at the largest remaining left endpoint strictly below it. This cut intersects every remaining interval that begins before the selected right endpoint. The algorithm removes those intervals and repeats. Since the selected intervals are disjoint, no smaller set of cuts can intersect them all. The witness rows, listed in order of selection with zero-based indices, are
\[
13,46,34,20,45,47,42,0,39,2,1,33,26,8,43,44,12,22,6.
\]
Thus 19 cuts are necessary and sufficient for this archive. The certificate applies a classical result to the observed gains.

\note{Precision and order} After rounding to six decimal places, 19 cuts still separate every pair. At five decimal places, two pairs tie and the other 46 require 21 cuts. For additive errors bounded by $e$, a cut guarantees separation precisely when it lies in $[l+e,h-e)$ for ordered gains $l,h$. Without the monotonicity constraint, a lookup table can assign a one-bit writer label to every observed gain even when the row is hidden. The dictionary stores the mapping, so the ordered-partition result gives no general lower bound on memory.

\supp{Ordered categories and missing pairs}\label{supp:10}\label{links}
After sorting the 96 distinct gains, consider a bin containing consecutive ranks $i+1$ through $j$. Let $X$ and $Y$ denote the sets of rows for the two respective writers represented in this bin. Its minimum contribution to the number of errors is
\[
 L(i,j)=
 \begin{cases}
 |X\cap Y|&\text{row disclosed},\\
 \min(|X|,|Y|)&\text{row hidden}.
 \end{cases}
\]
The optimal decoder chooses the majority label separately for each observable outcome. With $D_0(0)=0$ and infeasible entries set to infinity, the minimum number of errors for $b$ bins ending at rank $j$ satisfies
\[
 D_b(j)=\min_{b-1\le i<j}\big[D_{b-1}(i)+L(i,j)\big].
\]
The recurrence follows by conditioning on the endpoint of the penultimate bin, with rank zero denoting the empty prefix. When row identity is available, the maximum numbers of correct identifications for one through twenty bins are
\[
 48,56,61,66,71,75,78,80,82,84,86,88,89,90,91,92,93,94,95,96.
\]
An optimal twenty-bin partition places its bin endpoints at ranks
\[
 1,4,6,11,19,25,28,31,35,42,47,54,62,69,76,83,89,93,95,96.
\]
When row identity is hidden, perfect identification requires a boundary between any two adjacent ranks belonging to different writers. The 56 runs of consecutive ranks with a common writer therefore give the minimum number of bins. With two bins the maximum is 53 correct identifications out of 96.

\subsection{Loss of pairing}
Within a stratum of $n$ fits, let the full-rule gains $x$ and restricted gains $y$ be sorted separately in ascending order, with indices starting at zero. All values are distinct. The attainable win counts are a finite instance of sharp bounds from marginals \cite{pairBounds}. Define
\[
D(t)=\#\{x_i\le t\}-\#\{y_j\le t\},\qquad
p=\max_t D(t),\qquad q=-\min_t D(t).
\]
At a maximizing threshold, at least $p$ of the $x$ values at or below the threshold must be paired with larger $y$ values. At a minimizing threshold, the reverse argument forces $q$ wins. The number of wins for the full rule therefore lies in $[q,n-p]$. To attain the lower bound, pair $x_i$ with $y_{i+q}$ modulo $n$. Before the index wraps around, $x_i<y_{i+q}$, since otherwise $D(y_{i+q})<-q$. Only the $q$ pairs with wrapped indices can be wins. Similarly, pairing with $y_{i-p}$ gives a win for $i\ge p$, since otherwise $D(x_i)>p$. Both bounds are attained.

Exchanging two partners changes the win count by at most one. Two wins cannot become two losses, or conversely, because the sum of the two differences is invariant under the exchange. Such exchanges connect all permutations within a stratum, so every intermediate integer is attainable. For the full archive, $(n,p,q)=(48,5,4)$. Restricting matches to concordant verdicts gives $(44,5,4)$ and $(4,2,0)$ in the passing and failing strata, respectively, yielding $[4,39]+[0,2]=[4,41]$. The mean difference across all fits remains $(\sum x_i-\sum y_i)/48$ under every matching.

Removing block numbers alone leaves all 48 pairs identifiable. Both the original pre-intervention field and the shared cold scores (\texttt{cold\_T}) are unique across blocks. The bounds exclude row order and all such links.

\subsection{Partial loss of links}
Keep all links outside a set $J$ of $r\ge1$ blocks. Within $J$, let $\Pi_J$ contain the bijections that respect the recorded verdicts. The maximum attainable count of wins for the full rule is
\[
    \sum_{i\notin J}\one\{x_i>y_i\}
     + \max_{\pi\in\Pi_J}\sum_{i\in J}\one\{x_i>y_{\pi(i)}\}.
\]
Apply the preceding stratum bounds only to the unlinked values. If $J$ contains $b$ nonempty verdict strata, the win count can change by at most $r-b$. A stratum of size $s$ cannot switch from zero wins to $s$ wins or conversely, since its sum of differences is invariant. Hence it contributes a change of at most $s-1$. Table~\ref{tab:three} attains this bound for $r=3$ and $b=1$.

For each unordered triple we enumerated all six permutations and discarded any that crossed verdict strata. The maximum reached 25 in 936 triples. In 932 of these, the selected rows went from zero wins to two. In the other four they went from one to three. The remaining triples cannot reverse the majority. This audit uses the exact text values of the archived scores, with no rounding before comparison.

\supp{Local credit and fixed rules}\label{supp:11}\label{mapping}
\subsection{Local credit and cumulative performance}

A score that rewards an agent for repairing earlier damage can rise even as the agent's cumulative performance falls. Study A illustrates this problem over 24 successive edits. Both branches retain changes to the solver and its memory. One branch also retains updates to the editor, whereas the other computes and discards them. Each step yields a net service score $J$. The local measure credits recovery relative to the squared gap $P$ at the start of that step, according to
\[
 I=J-1+P/5,\qquad
 \sum_t\Delta I_t=\sum_t\Delta J_t+\tfrac15\sum_t\Delta P_t .
\]
Across 12,288 paired lifetimes, mean local credit increases by 0.045440 while cumulative net performance falls by 0.090393. The additional credit from larger starting gaps accounts for the entire difference of 0.135833. Both effects occur together in 6,014 lifetimes. The identity reveals an incentive in the scoring rule and makes no assumption about the agent's intent.

A stricter comparison evaluates the final and initial editors on identical solver states, weighting the two terminal branches equally. The estimated effect on the next edit is $-0.003224$, reversing the sign observed in an earlier 32-history pilot.

A separate intervention holds the update delay fixed and varies how the learner assigns credit to earlier actions. Including the derivative of next-step loss through the preceding action raises cumulative performance by 0.112701 relative to omitting that derivative. An estimator supplied by the researcher can also use past shocks to adjust the step size while the inference procedure remains fixed (see below). Several mechanisms can therefore explain an advantage over a learner with poorly timed updates.

The converse problem arises in teaching. A pupil that becomes less dependent on its teacher may perform better even as the measured effect of teaching declines (Appendix~\ref{supp:17}). We therefore report absolute scores, practice opportunities, costs and adverse outcomes wherever the records permit.

\subsection{A fixed rule with apparently novel behavior}

\note{Mapping} Let the true address and the initial guess be independent uniform draws from four labels. At each step, both values pass through the same map, drawn independently of the history and uniformly from all functions on the four labels. Equal values remain equal, whereas distinct values coincide after the map with probability $1/4$. Accuracy after $d$ maps is therefore $1-(3/4)^{d+1}$. Successive gains arise even though the procedure for drawing and applying maps remains fixed.

Now suppose a balanced display identifies the relevant pair for a fresh address. A uniformly placed query distinguishes the two members if it falls inside that pair and leaves them indistinguishable otherwise. With equally likely pairs and no orientation information, the probability of success is at most $(1+1/2)/2=3/4$. A fixed program that knows the orientation succeeds with certainty. The bound depends on the prior and on the information available to the program.

\note{Edit size} In a single-step relaxation of Study A, the shock is equally likely to have either sign. Its magnitude is three with probability $q$ and one otherwise. For residual $e$ and edit $a=ge$, the dependence of five times the expected loss on $g$ arises from the residual term $2(e-a)^2$, the spillover term $(1+8q)a^2$ and the cost $a^2$. Up to an additive constant, the objective and its minimizer are
\[
 e^2[(4+8q)g^2-4g],\qquad g^*=\frac{2}{4+8q}\quad(e\ne0).
\]
Under equal prior probabilities for lag-two repetition rates of 0.8 and 0.2, observing a repeat raises the posterior probability of the high-rate regime to 0.8. The predictive probability of another repeat is then 0.68. For a lagged magnitude of three or one, $g^*$ equals $25/118$ or $25/82$, respectively. A supplied counter suffices when past magnitudes are recoverable, although a zero edit can conceal them. This one-step calculation illustrates an available inference procedure without establishing that a trained agent used it.

\supp{Persistence of measurement gains}\label{supp:12}

\subsection{Measurement policies and evidence acquisition}\label{studyG}
Study G examines how one learner's measurements influence later decisions to acquire evidence. A source learner may purchase ten cue--normal pairs at one of two measurement ports, only one of which is informative. Some sources receive a free certificate instead. The resulting fit defines a metric on a six-dimensional instrument. Three subsequent learners use this metric to interpret three new pairs each and can purchase further measurements. Waiting can cost a learner four of its eight opportunities. Each purchase incurs the posted price plus 0.02. The outcome is signed agreement net of these charges, averaged over all eight original opportunities. Survey and writing costs are accounted for separately.

Although the designer specifies the ports, fitting procedure, purchase options and writing operation, the source's choices affect performance. Across 65,536 origins, its realized advantage averages 0.190921 over denial of access and 0.189819 over a fixed port. Replacing the fitted metric with the identity for buyers without certificates changes the first successor's pattern of purchases in 27,996 lifetimes. After integration over new deployment inputs, the estimated mean gains from retaining the metric for the three successive learners are
\[
          +0.032261,\qquad +0.027334,\qquad +0.024173.
\]
The original joint criterion includes an informative purchase, gains for the source, positive integrated gains for all three successors and a change in purchasing behavior. Of the 19,907 lifetimes that satisfy it, only 4,147 also show gains on all three realized outcomes in a retrospective comparison.

\note{Conditional effects of metric revision} Updating the metric while training new students increases the sum of successor values by 0.006366 on average relative to retaining the initial fit. Among the 31,352 sources that paid without a certificate and selected the informative port, the same update \emph{reduces} this sum by 0.002823 on average. Purchase history defines this subgroup before the comparison, so the difference between groups cannot identify the causal effect of paying. In a separate experiment, a retained writing layer was beneficial again after 24 stations, although the benefit of a further update did not replicate (Appendix~\ref{supp:15}).

The purchases establish that a learner used a supplied set of options differently. They leave open whether it devised a new question.

\note{Study G} Let $H$ indicate a purchase at the informative port without certification. Define $X$ as the sum, over successors, of the differences in integrated value between revising the metric and retaining its initial fitted value. The first successor's contribution is zero by design. Retrospectively, we can decompose the mean as
\[
 \overline X=\overline{HX}+\overline{(1-H)X}
             =-0.001350735+0.007716525=0.006365790.
\]
\begin{table}[!htb]
\centering\small
\setlength{\abovecaptionskip}{0pt}\setlength{\belowcaptionskip}{5pt}
\caption{Study G. Difference in integrated value between revising the measurement metric and retaining its initial fit, by purchase history.}\label{tab:metric}
\renewcommand{\arraystretch}{1.13}
\begin{tabular*}{0.94\linewidth}{@{\extracolsep{\fill}}lrrr@{}}
\toprule
\textbf{Group} & \textbf{Origins} & \textbf{Mean difference} & \textbf{Harmed}\\
\midrule
$H=1$ &31,352&$-0.002823481$&24,358\\
Other &34,184&$+0.014793769$&14,950\\
Together &65,536&$+0.006365790$&39,308\\
\bottomrule
\end{tabular*}
\end{table}
The complementary group comprises nonbuyers, certificate recipients and buyers at the uninformative port. Both contributions to the overall mean use the full sample as their denominator. Table~\ref{tab:metric} reports the corresponding conditional means. The overall mean is positive even though a majority of origins incur losses.

\note{An exact competitor} Let the incoming metric $P$ be positive definite and the cue matrix $G$ have full row rank. Define $A=GPG^\top$ and $K=PG^\top A^{-1}$. For fitted targets $Y$, the student is $B=Y^\top K^\top$. Projecting the residual and reading back the student gives
\[
 P-KGP+B^\top B=P+K(YY^\top-A)K^\top.
\]
The identity follows from $KAK^\top=KGP$. The right-hand side updates the metric directly from moments, without reading back the student. The original audit found no changes in purchasing decisions under this substitution. The deployed system still uses the student's decoder. This exact alternative limits the extent to which those decisions can be attributed to learning how to learn.

The primary criterion also required a positive realized total, gains in both source comparisons, integrated gains for each successor and for all successors combined, and changes in the purchase mask under both reset and instrument restriction. Instrument restriction also changes confidence. Several conditions depend on the same outcomes.

\supp{Study Chain. Teaching gains and the cost of a further update}\label{supp:13}
\noindent We evaluated each of four fixed policies on 12,288 paired lives. Noisy observations reveal parts of a common five-dimensional contraction. After inspecting preliminary measurements, the agent can purchase a survey at either of two ports, only one of which measures the relevant contraction. The other measures an unrelated contraction. Two subsequent classrooms provide fresh measurements regardless of later decisions. A matrix carries information between classrooms. At deployment, the agent selects which sign probes to purchase. By rotational symmetry, the expected product of the signs conditional on two nonzero directions is $1-2\theta/\pi$, where $\theta$ is the angle between them.

\note{Two decisions} Each contrast assigns zero to observations outside the 18,074 purchases at the informative port and averages over all 49,152 origins. Replacing the original teacher with its pupil for the final update increases integrated utility by 0.005850 when both teachers pay the update fee. Relative to deploying the parent directly, the new state gains 0.005814 when both arms reserve an update. If the parent can avoid that fee, the gain falls to
\[
 0.00581374251-0.015(18074/49152)=0.00029799544.
\]
This gain falls below the 0.001 margin. The joint primary criterion failed even though 31 of 37 contrasts met their directional requirements.

\note{A compact rival} A fixed writer replaces $A$ with $A(I-T)+0.95Y$, where $T$ projects onto the observed subspace and $Y$ is the measured cross-moment. The decoder uses a regularized inverse, while the learned decision rules for surveys and probes remain in place. Substituting the pupil for the original teacher also improves utility under this alternative, by +0.006717. For two writers receiving the same observations, the difference between their states evolves as $\Delta'=\Delta(I-T)$. Independent isotropic projectors of rank three satisfy $\E T=0.6I$, so the expected squared Frobenius distance after two updates is $0.4^2=0.16$ times its initial value. A difference can thus persist across updates. Its value to a recipient depends on the decision the recipient faces.

\supp{Study Port. Update rules at a common posterior}\label{supp:14}
We evaluated each of six fixed systems on 32,768 paired origins (Table~\ref{tab:port}). The edited teacher and its paired control share a paid calibration record and the exact posterior over six states. The control receives a zero increment at the same reserved charge. Even with identical calibration information, the two teachers can represent it differently. On a fresh task board C, the teacher contributes to both decoding and writing. Board D inherits the resulting rule. Net utility accounts for report prices, computation, writing and a penalty for any loss of performance on the earlier board.

\note{Selective substitution} Let $Y_{ij}$ denote realized net utility when the edited teacher supplies the decoder if $i=1$ and the writer if $j=1$. The paired control supplies each remaining component. With the purchase schedule fixed, the conditional writer effect $W=Y_{11}-Y_{10}$ measures the contribution of the edited writer when the edited decoder is already in use. The interaction subtracts $Y_{01}-Y_{00}$ from $W$.
\begin{table}[!htb]
\centering\small
\setlength{\abovecaptionskip}{0pt}\setlength{\belowcaptionskip}{5pt}
\caption{Paired differences in net utility at a common posterior in Study Port.}\label{tab:port}
\renewcommand{\arraystretch}{1.13}
\begin{tabular*}{0.94\linewidth}{@{\extracolsep{\fill}}lrrr@{}}
\toprule
\textbf{Board} & $Y_{11}-Y_{00}$ & $W$ & \textbf{Interaction}\\
\midrule
C & 0.005782 & 0.001758 & $-0.000903$\\
D & 0.002925 & 0.001054 & $-0.000939$\\
\bottomrule
\end{tabular*}
\end{table}
Replacing the inputs to both writers with an ordinary estimate reduces utility more for the control, widening the gap on C by 0.001330. The sign of the resulting contrast therefore depends on which arm suffers more from the removal.

\note{An unattainable target} Lifetime net utility falls short of an exact filter's utility by 0.287138. Given the available information, the conditional mean $m$ of a label $y$ maximizes expected score because the conditional expectation satisfies $\E[2ry-r^2]=m^2-(r-m)^2$. The filter can restore the earlier rule without loss of retention, and purchases cannot affect future evidence. Under the common initial controller, the only possible saving is 0.002 for stopping the initial survey immediately at one of four equally likely prices. The resulting population upper bound of 0.0005 precludes the required gain of 0.005. The joint criterion failed. A change in available information or prices would require a new bound.

\supp{Study Relay. Rule transfer and its deployment}\label{supp:15}
\noindent Two separate development experiments reverse the sign of feedback from the second station. The actuator persists with probability 0.55. Otherwise, it is redrawn uniformly from eight possibilities. Targets change independently. Each fit supplies 128 paired lives. The initial and fresh cohorts comprise 30 and 12 fits, respectively.

\note{Direct use} One architecture updates a calibration matrix. At each of two transitions, the incoming rule can contribute to decoding or to calibration. Crossing the four routes yields 16 conditions. Averaging the signed marginal contributions over all 24 orders of substitution decomposes the net difference by telescoping. In the fresh cohort, relative to identity calibration, direct use at both transitions accounts for 0.030578 of the total 0.031033. The two calibration calls account for 0.000336. These allocations depend on the reference condition, and a small mean can conceal effects of opposite signs.

\note{New coefficients} A separate network supplies either an experienced or an initial output layer following the same history. Its rule at station 25 determines how a supplied delayed target informs a new update at 26. The readouts at 27 differ only through the new layers. The procedure repeats from a fresh initialization at 28. The net scores in Table~\ref{tab:relay} account for both measurements, computation and retention loss. They exclude the costs of the shared history, teaching and transplantation.
\begin{table}[!htb]
\centering\small
\setlength{\abovecaptionskip}{0pt}\setlength{\belowcaptionskip}{5pt}
\caption{Paired differences in net scores for the original and new cohorts in Study Relay.}\label{tab:relay}
\renewcommand{\arraystretch}{1.13}
\begin{tabular*}{0.94\linewidth}{@{\extracolsep{\fill}}lrr@{}}
\toprule
\textbf{Paired net difference} & \textbf{Initial} & \textbf{Fresh}\\
\midrule
Source at 25 & 0.130439 & 0.131554\\
First recipient at 27 & 0.003083 & $-0.000117$\\
Second recipient at 29 & 0.000051 & 0.000031\\
\bottomrule
\end{tabular*}
\end{table}
For the first recipient, the descriptive 95\% Student intervals across fits are $[0.000589,0.005577]$ in the initial cohort and $[-0.003602,0.003368]$ in the fresh cohort. The latter interval includes both zero and the initial mean, leaving the reliability of the gain unresolved. A posterior target based on the known persistence law yields +0.004681 at the first transfer. At both transfers, the treated branch scores below this alternative in absolute terms in every fresh fit.

\supp{Study Sign. Bounds on the effect of a distant teacher}\label{supp:16}
\noindent A persistent sign $S$ accompanies a sequence of fresh, equiprobable target signs $y$. The prediction is $wg$, where $g=Sy\epsilon$ and the independent error sign has mean 0.90. The score before fees is $1-(wg-y)^2-0.25(wg)^2$. The fresh weak clue and the incoming clue, $b,d$, are symmetric signs that are conditionally independent given $S$. Their respective correlations are 0.30 and $x$ with $S$. Initially, $x=0.80$. The rule sets $w=bs$ when the clues agree and $bt$ otherwise. Given the channel, two coefficients at initialization and two reused at subsequent steps suffice.

Let $M(z)$ denote the expected majority sign of 17 independent signs with mean $z$. The conditional mean of the next clue is $h(w)=M(0.74304w)$ under independent errors and $0.774M(0.96w)$ when a common error sign of mean 0.774 multiplies all votes within a transfer. Expanding the agreement indicator $(1+bd)/2$ yields
\[
 x'=0.15[h(s)+h(t)]+Cx,\qquad C=[h(s)-h(t)]/2.
\]
Expected utility has slope $B=(s-t)[0.90-0.1875(s+t)]$ with respect to $x$. The comparison replaces only the initial gain with $0.216b$ at equal fees. Define $H=h(1)$ and $u=0.30h(0.216)$. Since $x_2=0.55h(s_1)-0.25h(t_1)$, oddness and monotonicity imply $|x_2|\le 0.8H$ and $|C|\le H$. On the coefficient square $[-1,1]^2$, monotonicity in each argument implies $|B|\le1.8$. It follows that
\[
 \Delta J_{24}=B_{24}(x_2-u)\prod_{j=2}^{23} C_j
 \le 1.8(0.8H+u)H^{22}.
\]
Equality holds for $s=-1,t=1$ throughout, since the 22 negative multipliers cancel in pairs. The restriction $s\ge t$ makes $B,C$ nonnegative and replaces $+u$ with $-u$ in the sharp bound, which is attained at $s=1,t=-1$. Under shared errors the two upper bounds are 0.004899 and 0.003052, respectively. The larger bound rewards inversion of the reference. Across 30 staged fits, the observed gap under shared errors is +0.002450, although both arms have negative terminal scores in every fit. With independent errors, terminal means are 0.184360 and $-0.654947$. With shared errors, they fall to $-0.866398$ and $-0.868848$, respectively. These bounds hold on the closed square and can be approached in the limit under a hyperbolic tangent parameterization.

\supp{Precision and the magnitude of a teaching advantage}\label{supp:17}
In Study Precision, the learner's initial estimate and the target are independent vectors drawn uniformly from the unit circle. Let $v$ denote their difference and $r$ the frozen teacher's error. Expected service is $0.98-\tau^2-\|v\|^2/2$. Trials at opposite displacements $\pm dx$ share a common disturbance. Taking the difference between their squared losses and adding the teacher's measurement error yields
\[
 v^+=(I-\eta N^2xx^\top)v-\eta\tau ENx+
 \frac{\eta x}{4d}\big[(r^\top u)H+\tau Z\big].
\]
Here $\eta=0.22$ and $\tau=0.12$. The directions $x,u$ are uniform on the unit circle, and $N,E,H,Z$ are standard normal variates. Each step uses six fresh, independent draws.

Since $\E[xx^\top]=\E[uu^\top]=I/2$, $\E[N^4]=3$ and all noise cross terms have zero mean, we obtain
\[
\begin{aligned}
 \E[\|v^+\|^2\mid v,r]&=a\|v\|^2+b\|r\|^2+e,\\
 a&=1-\eta+3\eta^2/2,\quad b=\eta^2/(32d^2),\\
 e&=\eta^2\tau^2(1+1/(16d^2)).
\end{aligned}
\]
For $G=\sum_{h=0}^{11}a^h$, the mean squared error of each fresh pupil satisfies $M_{j+1}=2a^{12}+Ge+GbM_j$. With equal fees, the inherited difference in service thus scales as $(Gb)^j$ at depth $j$. Tripling $d$ in both lessons reduces the expected gap after the second lesson by a factor of 81 while reducing errors in both branches.

\note{Development comparison} The source's 48 steps remain unchanged. Across 30 paired seed blocks of 1,024 triples, increasing $d$ from 0.15 to 0.45 raises terminal service after two fees of 0.0365 each from 0.524914 to 0.735201 for the birth branch and from 0.668791 to 0.736824 for the experienced branch. The observed gap contracts from 0.143877 to 0.001622. On these fixed schedules, a surcharge above 0.002835 per wide pair would eliminate the experienced branch's gain.

\supp{Writer calibration and a corrected diagnostic}\label{supp:18}

\subsection{Transferring an update rule at fixed predictions}\label{studyWriter}
Study Writer separates the program that interprets a problem (the reader) from the rule that writes an update (the writer). The source may purchase practice at sales 5, 10 and 15 of a 20-sale lifetime. A learned proposal mechanism converts four symmetric contrasts into a candidate revision. A gain above 0.002 on an independent evaluation permits the source to install the revision at a cost of 0.0005. The archive records 20,306 purchases and 12,996 retained edits across 30 fits of 256 lifetimes each.

A gate built into the system disables writer features on ordinary tasks. Fixing the reader therefore fixes predictions on those tasks. Gradients during teaching can bypass the gate, allowing the effect of a writer substitution to appear when the pupil teaches another learner. Let $S_{ij}$ denote the second pupil's score relative to the reference when the first pupil's reader $i$ and writer $j$ come from the early ($0$) or developed ($1$) branch. Course fees are equal across conditions (Table~\ref{tab:writer}).
\begin{table}[!htb]
\centering\small
\setlength{\abovecaptionskip}{0pt}\setlength{\belowcaptionskip}{5pt}
\caption{Change in the second pupil's score under paired component substitutions in Study Writer.}\label{tab:writer}
\renewcommand{\arraystretch}{1.13}
\begin{tabular*}{0.94\linewidth}{@{\extracolsep{\fill}}lr@{}}
\toprule
\textbf{Paired change} & \textbf{Mean}\\
\midrule
Both components, $D=S_{11}-S_{00}$ & $+0.008261112$\\
Writer at old reader, $A=S_{01}-S_{00}$ & $+0.008170644$\\
Reader at old writer, $B=S_{10}-S_{00}$ & $+0.000098269$\\
Remainder, $D-A-B$ & $-0.000007801$\\
\bottomrule
\end{tabular*}
\end{table}

In fit 1, the combined change is $D=0.172637543-0.164100554=0.008536989$. Replacing the writer alone yields 0.008559814, exceeding the combined change. The ratio of means across fits, $\bar A/\bar D=0.989049$, compares the effects of two interventions. The example shows why that ratio cannot in general be interpreted as the fraction of improvement attributable to the writer.

After course fees, the second pupil's score rises from 0.756270 to 0.764531. A competitor with a bank of calibrations fitted using scale labels scores 0.000222 higher on the terminal evaluation, with a paired interval that includes zero. Appendices~\ref{supp:20}--\ref{supp:21} examine whether separate validation procedures can reject harmful proposals.

In Study Writer, each measurement packet contains four symmetric pairs. For utility $-\|Y-Xq\|^2/m$ on common practice data, taking the difference in utility at $q\pm0.18e_k$ and dividing by $0.72$ yields the $k$th component of $X^\top(Y-Xq)/m$. The proposer receives the current writer and the four transformed contrasts. It subtracts its output at zero contrast before projecting the proposed writer onto a ball of radius three. An independent validation gain above 0.002 permits installation at a cost of 0.0005.

\note{Acquisition costs} Across 30 fits of 256 lives, the source purchased 20,306 packets and retained 12,996 edits. Charging the entire mean inquiry cost of 0.198505 to one expected terminal sale reduces an advantage of 0.008261 to $-0.190244$. Accounting for twenty sales net of inquiry costs and one realized terminal sale gives $+0.307330$ relative to the reference. A fixed competitor purchases once, uses both pair means and contrasts, and validates a writer using a 16-bin calibration fitted with privileged scale labels. On combined receipts, Writer trails this competitor by 0.271997 and scores lower in all 30 fits. The two systems use different training information and arithmetic.

\note{Response extension} A separate variant shifts a nonlinear response along the ratio axis $r=j/g$. At $g=1$, a diagnostic used $gT$ in place of the deployed third feature $jT$, where $T=\tanh(3(r-0.25))$. The difference lies in the original span of $1,r,T,rT$. The absolute projection error is therefore unchanged, although normalizing by the response norm can change the classification.

Across 81 probes on $[-0.5,0.5]$, the corrected count above 1\% relative error is 2,541 of 5,760, down from 2,782. The correction moves 272 cases above the threshold and 513 out of that group. At amplitude 0.36, the mobile variant trails a separately fitted tangent approximation by 0.002010 in terminal net utility. Departing from the original span need not improve performance.

\supp{Study Survey. Interaction in experimental design}\label{supp:19}
In Study Survey, $z_0,z_1$ denote the initial and retained five-dimensional states. The slow network weights remain fixed. The first lesson uses $z_q$ to choose probes, $z_r$ to interpret responses and $z_i$ to initialize the update. The pupil receives $z_i+\delta(q,r)$ and uses that state in all three roles when teaching. Let $S_{qri}$ denote the second pupil's service relative to its own baseline after a charge of 0.015 for twelve readings. The effect of changing the probe design is $d_{ri}=S_{1ri}-S_{0ri}$.

Across 30 development fits of 192 lives each, changing the design input improves service by 0.000007 at the initial writing state and by 0.009752 at the retained state. The paired interaction is 0.009745 $[0.005204,0.014285]$. Separating the two roles of the writing state, interpretation and initialization, yields the decomposition
\[
 d_{11}-d_{00}=
 \tfrac12\sum_i(d_{1i}-d_{0i})+
 \tfrac12\sum_r(d_{r1}-d_{r0}).
\]
The two terms are $-0.013775$ and $+0.023520$, respectively. The first is the mean of $-0.024666$ and $-0.002884$. Adding $z_r-z_i$ to the correction makes the updated state independent of the starting state for fixed probe design and interpretation. Combining states from different conditions can misalign the correction with its reference.

\note{A separate fixed planner} Under shared latent offsets, the four mean credits for the design and calibration conditions at a fixed start, ordered as $00,01,10,11$, are 0.265956, 0.244135, 0.192089 and 0.207216. Calibration mitigates the adverse effect of changing probes. Despite an interaction of $+0.036949$, the joint change reduces credit by 0.058740 on average and lowers all 30 block means. With independent offsets, the signs reverse to $-0.007056$ and $+0.016995$, respectively. These development simulations illustrate why an adoption decision requires a direct comparison of the candidate's delivered value with that of the available alternative.

\note{One revised question} In a separate 30-fit panel, a supplied posterior planner revised only the ninth edge of a measurement forest. Relative to a fixed schedule with the same purchase count, this revision increased realized second credit by 0.007023 $[0.006729,0.007318]$. Of 3,840 schedules, 1,874 improved and 190 declined. Replanning required additional computation. The rationale for fixing the first schedule was the potential for information leakage through the choice of edges. In an acyclic graph, nine edges restricted to three groups of four vertices identify those groups by connectivity alone, even when all responses are erased.

\supp{Study J. Transfer of experimental directions}\label{supp:20}
A teacher can transmit a direction for experimentation while leaving the learner to infer which sign of the change is beneficial. Study J examined this distinction in an environment with six sources whose reliability could reverse. Each learner made a prediction after one projection and then purchased an orthogonal reading. Each reading cost $0.015$.

\note{Testing candidate updates} The teacher transmitted an unsigned axis in the space of update coefficients. The learner tested eight pairs of opposing changes and selected a proposal after 72 steps. Over the next 72 steps, it compared the proposal with the incumbent and adopted it only if the score difference was positive. The paired tests provided directional evidence even when the learner rejected the proposal. Stage averages imply 23,064 adoptions in 44,544 repeated decisions along the full paths.

\note{Independent evaluation} After $A$ guided $B$ and $B$ guided $C$, a fresh recipient used $C$'s ten frozen coefficients for 320 steps while retaining the ability to update its working memory. Across 1,536 paired lineages, the full path had a mean net advantage of $0.002715$ over omitting score weights and $0.002578$ over misaligning them when $B$ accumulated directions. Both controls preserved feedback within each block.

Only these two of the four paired 95\% bootstrap lower bounds exceeded $0.002$. Withholding $A$'s axis reduced the mean score by $0.000697$ but improved scores in 666 lineages. Bypassing $B$ entirely yielded a full-minus-bypass contrast of $-0.000032$ with interval $[-0.000427,0.000362]$. The evidence helped identify a useful direction, yet the comparison did not establish an advantage for an intermediate experimenter over direct teaching. A separate 640-plane task yielded a full-minus-bypass contrast of $-0.003049$ on its own service scale. The two comparisons cannot be pooled.

\supp{Study K. Upper bounds on selection gains}\label{supp:21}
In Study K, a teacher learned eight coefficients that weighted evidence about proposed updates. It could revise those coefficients while retaining its current estimate of the environment. Of 192 development lineages, 159 ended stage $B$ with revised coefficients. Transmitting the revised coefficients to $C$ in place of the inherited ones, while holding $B$'s outgoing environmental estimates fixed, changed the terminal measurement subspaces in $82.29\%$ of cases. The mean downstream gain was $-0.000037$. Validation relied on observations along earlier directions, although a proposed policy could have selected different measurements.

\note{A restricted upper bound} At each of three revisions, a selector can accept or veto the program change. For lineage $i$, let $s_i(a)$ denote mean terminal service over 32 recipients under path $a$. Every selector on this panel satisfies
\[
 \frac1n\sum_i [s_i(a_i)-s_i(000)]
 \le \frac1n\sum_i [\max_{a\in\{0,1\}^3}s_i(a)-s_i(000)] .
\]
Recomputing the transmitted coefficients with $B$'s actual observations and environmental estimates held fixed gave a hindsight upper bound of $0.000279$ above inheritance. Allowing vetoes to change subsequent observations and training raised the bound to $0.000826$ above continuous veto. Even with hindsight, the selected paths trailed a fixed update rule using its own measurements by $0.003129$ and continued practice with equal opportunity by $0.000398$ in mean net service.

\note{A different menu} On 256 separate development lineages with 24 recipients each, K$'$ compared inheritance with three proposals generated along a fixed trajectory. The reported gain from hindsight selection over inheritance was $0.000425$. The three analyses allow different sets of choices. None provides an upper bound for a teacher free to design a new test or guarantees performance on fresh lineages.

\supp{Prediction after a change in initial conditions}\label{supp:22}\label{restart}
\note{Sufficiency of five observations} Index the observed signs from zero. If the first five observations are consistent with both a lag-two law of sign $a$ and a lag-three law of sign $b$, then
\[
 x_4=x_0=bx_1,\qquad x_3=ax_1=bx_0.
\]
These equalities imply $x_1=bx_0$ and $a=1$. The two laws therefore generate the same constant or alternating sequence indefinitely. Agreement with a lag-one law likewise extends to the entire sequence, and the observations determine the sign for each candidate lag. Four signs need not suffice. The string $++--$ is consistent with negative signs at lags two and three, but the two laws predict opposite next signs.

\note{Independent starts} For $r\ge1$ independent records conditional on a common law, define $t=2^{-r}$ and $D(t)=1+t+t^2$. Ambiguity remains only if all records are constant or all are alternating. The initial polarity may vary across records. In either case, counting the independent initial signs gives relative likelihoods $1:t:t^2$ for the three compatible laws in increasing order of lag. The two cases together have prior probability $D/3$. Selecting the most likely law thus gives an unconditional error probability of $(t+t^2)/3$.

Let $A$ denote the probability, under the true law, that the first two signs agree after a restart. This probability is one or zero for lag one and one half for either longer lag. For each ambiguous panel, the posterior support of this probability lies weakly on one side of one half. A single classification decision is therefore optimal for every compatible law, yielding the same expected accuracy as an oracle that knows the law,
$\frac13+\frac23\cdot\frac12=\frac23$.
Under squared loss for the binary outcome, the oracle risk is $\frac23\cdot\frac14=1/6$. The excess risk of forecasting the conditional mean equals the expected conditional variance of $A$. Only the ambiguous panels contribute, giving
\[
 \frac D3\cdot\frac{D-1}{4D^2}=\frac{D-1}{12D}.
\]
Extending the original sequence cannot resolve this ambiguity. Restarting under an independently drawn law would change the prediction problem.

\supp{The value of a forecast without a class label}\label{supp:23}
Each complete five-sign record costs $c>0$. The objective is to minimize the expected loss on one fresh binary forecast plus the cost of all records purchased under the same hidden law. Once the records identify the law, further purchases have no value. For an ambiguous panel, the probability that ambiguity persists after one more start is $D(t/2)/D(t)$, the posterior average of the three probabilities $1,1/2,1/4$. The resulting one-step reduction in conditional squared risk is
\[
 g(t)=\frac{D(t)-1}{4D(t)^2}-\frac{D(t/2)-1}{4D(t)D(t/2)}
     =\frac{2t+3t^2}{16D(t)^2D(t/2)}.
\]
With $C=4+2t+t^2$,
\[
 g'(t)=\frac{(1-2t)(8+32t+36t^2+20t^3+6t^4)}
 {4D(t)^3 C^2}\ge0,\qquad 0<t\le1/2 .
\]
Since an additional observation either resolves the ambiguity or halves the argument of the gain function, the marginal value of information cannot increase along any continuation. The first purchase reduces risk by $1/4-17/84=1/21$, which exceeds $g(1/2)=4/147$. The optimal policy buys another record whenever the next expected reduction strictly exceeds the price, stopping in case of equality. Indeed, a single profitable purchase improves on stopping. Once the conditional net gain is nonpositive, all subsequent conditional net gains are also nonpositive. Summing these increments rules out a profitable continuation. Bounded loss extends the argument by truncation to purchase counts with finite expectation. Stopping dominates any policy with infinite expected fees.

At a price of 0.02, the reduction $g(1/4)=704/32193$ still exceeds the price, whereas $g(1/8)<0.02$. The optimal policy purchases at most three records, with mean $1+7/12+7/16=97/48$. If the objective is accuracy in predicting agreement, the first purchase improves accuracy by $1/6$ and further purchases yield no gain. The choice of objective thus determines whether another observation is worth its cost.

\supp{The measurement boundary in Study Geometry}\label{supp:24}

Each layout in Study Geometry contains eight visible unit vectors in five dimensions. A measurement route starts at the origin, visits distinct vectors and returns to the origin. The instrument produces one noisy reading at the end of the route and no intermediate readings. Noise is independent across exposures.

Let the sum of the oriented areas $u\wedge v$ over consecutive positions be $f$. For a fixed route, the state-dependent component of the variance is proportional to the inner product of the hidden vector with the dual of $f\wedge f$. On routes of at most four moves, the area bivector is decomposable or zero. For the longest such route, $0,u,v,w,0$, we have
\[
 f=u\wedge v+v\wedge w=(u-w)\wedge v,\qquad f\wedge f=0.
\]
The vertices need not be coplanar, as the choice of three distinct coordinate vectors for $u,v,w$ illustrates. If the learner has access only to these readings, any policy restricted to routes of at most four moves induces the same distribution of actions and observations under every state, even when the learner chooses routes adaptively. A fifth move allows a fourth intermediate vertex and can make $f\wedge f$ nonzero.

The prediction target is the mean squared reading on a specified route the next day. The simulator supplies the future readings needed to evaluate the forecast without revealing a class label. Across 6,144 development layouts in 48 blocks, an analytic design using 32 exposures on one selected route reduced squared prediction error by 0.018335 relative to always predicting one. Repeating the target route gave a reduction of 0.013823. When the simulator independently redrew the hidden state before measuring the target, the gain of the original policy fell to $-0.018109$.

These comparisons exclude measurement costs. The supplied program uses geometry both to select a route and to interpret the resulting observation. Its performance measures the value of access to a five-move route, leaving open whether a learner could discover that design on its own. Appendix~\ref{affine} allows the program to decline a measurement when its expected gain falls short of its cost.

For each complete exposure along a route in Study Geometry, the normalization, response vector and conditional observation law are
\[
 a_s=\|f_s\|^2+0.16,\quad v_s=0.96\,*(f_s\wedge f_s)/a_s,\quad
 Z_s\mid g\sim N(0,1+g^\top v_s).
\]
Here $g=\theta h$, where $h$ is uniform on the unit four-sphere and $\theta$ is an independent fair sign. The star denotes the oriented Euclidean dual. The orthogonal normal form of the area bivector is $f=\alpha e_{12}+\beta e_{34}$ in a suitable basis. Since $\|f\wedge f\|=2|\alpha\beta|\le\|f\|^2$, all conditional variances are positive. Conditional on the state and route, noise is independent across exposures.

Every route of at most four moves yields a standard normal reading. If the policy has no other source of information, induction on the successive choices shows that the entire adaptive transcript, including the actions, has the same distribution under every state. For the five-move route through $e_1,e_2,e_3,e_4$, the area is $f=e_{12}+e_{23}+e_{34}$. At $h=e_5$, the variance is $1\pm1.92/3.16$. However, simultaneous sign reversal of $\theta,h$ preserves the likelihood. The ability to distinguish states at a fixed orientation therefore does not identify the hidden class when the orientation is unknown.

\note{Dependence across exposures} The lower bound can fail when complete routes share a Gaussian excitation. Suppose the covariance on area coordinates is $I+0.96\theta Q(h)$, where $f^\top Q(h)f=\langle h,*(f\wedge f)\rangle$. Each observation projects the shared excitation onto $f$, adds independent noise of variance 0.16 and normalizes the result by $\sqrt{a_s}$. For $h=e_5$, polarization gives the readings on triangular routes of areas $e_{12}$ and $e_{34}$ a covariance of $0.96\theta/1.16$. Short routes can then convey information jointly, even when each marginal distribution is uninformative.

\supp{Identification under a geometric prior}\label{supp:25}
The quadratic features $ff^\top$ lie in a space of dimension 55. A quadratic form that vanishes on every simple area has zero coefficients on all squares and on products of pairs sharing a vertex. This follows by evaluating the form on basis areas and on sums of two basis areas with a common vertex. For each set of indices $i<j<k<l$, three terms remain. Evaluating the form at
$(e_i+e_k)\wedge(e_j+e_l)$ and $(e_i+e_l)\wedge(e_j+e_k)$
forces their coefficients to be proportional to $(1,-1,1)$. Conversely, the identity
\[
 f_{ij}f_{kl}-f_{ik}f_{jl}+f_{il}f_{jk}=0
\]
holds for every simple area. The five relations have disjoint supports and hence give five independent Pl\"ucker relations \cite{newGeom}. The dyads of short routes therefore span 50 dimensions. Every simple direction belongs to the support, as witnessed by the route with intermediate vertices $u,v,-u$ for orthonormal $u,v$. This design calculation uses only public coordinates.

In the archived development panel, increasing the number of short rows from 49 to 50 raises mean conditional service by 0.004841. All 48 blocks have ranks 49 and 50 at the respective sample sizes. The 256-row comparison yields a mean difference of zero at the recorded precision.

\note{A stronger control} All five quadratic forms have trace zero, so the identity lies in the span of the short dyads. Extend the ten diagonal basis dyads to a basis of 50 short dyads. The identity is the sum of those ten diagonal dyads, so replacing any one of them by the identity preserves rank. Replacing any one of the other forty reduces rank. For independent continuous uniform designs, 49 rows together with the identity generically suffice. The first construction exhibits a nonzero minor of full rank. Its determinant is analytic on the product of spheres and hence vanishes only on a set of measure zero. This post hoc argument establishes a rank property alone. It gives no measured outcome for a modified learner and precludes a universal requirement of fifty samples.

\supp{Sensitivity to the choice of measurement route}\label{supp:26}
Study Geometry evaluates a learned route-selection policy using a different objective from the forecasting task. A network of widths 14, 16 and 1 takes six pairwise inner products, their squares, $\log a_s$ and $1/a_s$ as inputs. On each of 384 practice layouts, two independent batches of 32 exposures to the same unknown class yield mean squares $X_1,X_2$. The product of the centered mean squares has conditional expectation $(g^\top v_s)^2$. Training uses 40 full-batch Adam updates with rescaled targets. The initial learner uses the first candidate route. At each of two subsequent teaching stages, a fresh learner selects its teacher's highest-ranked route among 24 candidates half the time and the first route otherwise. The curriculum is the only information transferred.

At evaluation, the learner receives one exposure each from a positive reference, a negative reference and an unknown class along the same axis. It classifies the unknown exposure by the sign of $(Z_+^2-Z_-^2)(Z_{\rm unknown}^2-1)$. A correct classification earns one unit and an error earns one half. Each application costs $15/4096$. Practice incurs a separate cost of 30 per lifetime, or 0.007324 per application when amortized over 4,096 uses.

Across 48 fits, the first learner improves conditional expected service by 0.003055 over random selection and by 0.000403 over a volume heuristic. The sampled three-exposure difference from random selection is 0.004232, with a descriptive paired interval that includes zero. The final learner exceeds random selection by 0.003520. In a separate comparison, the middle learner receives a random curriculum in place of the initial teacher's choices and then teaches the final learner. The archive records changes in 5,653 of 6,144 final routes after accounting for reversal. The final conditional difference is $-0.0000034$. No equivalence margin was tested.

These evaluations require labeled references, whereas the prediction task in the main text requires none. Prior work has examined learned policies for experimental design \cite{newDesign}. In the present study the designer supplies both the available routes and the objectives.

\supp{Partial persistence of the target state}\label{supp:27}\label{affine}

In a separate development panel, each five-move exposure costs $5/4096$ and the target is the mean square of 32 fresh readings. Before observing any data, the policy selects a route and an exposure count $m$ from zero through 32. A count of zero incurs no cost and gives the baseline prediction of one. The optimal affine predictor depends on the covariance $b$ between the route and target variances, the variance $v$ of the route variance across hidden states, and the expected within-route noise term $D=2(1+v)$. When the hidden state persists, the expected net gain is
\[
 U(m)=\frac{b^2m}{vm+D}-cm .
\]
The final term deducts the total exposure fees. By concavity, a positive net gain is attainable if and only if the first exposure on some route has positive value, equivalently $b^2>c(2+3v)$. The supplied optimizer attains the maximum within the class of affine predictors.

\begin{figure}[!htb]
\centering
\includegraphics[width=\linewidth]{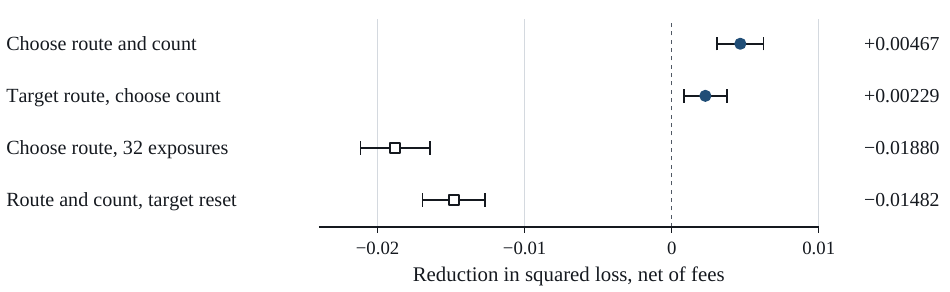}
\caption{Net reduction in squared prediction loss relative to abstention in Study Geometry. Points are means over 48 blocks of 128 new layouts. Bars extend 2.012 paired standard errors on either side. The last condition independently redraws the target state while retaining the original policy.}\label{fig:paid}
\end{figure}

The optimizer purchased 26,988 exposures on 2,590 of 6,144 layouts. Of the layouts with a purchase, 2,447 used a route distinct from the target even after accounting for reversals, and 1,372 incurred a loss relative to abstention. Allowing the optimizer to choose the route increased mean net gain by 0.002377 over optimizing the exposure count on the target route alone.

Let $X$ denote the mean of $m\ge1$ squared exposures along route $s$ and $Y$ a fresh target average for route $t$. The hidden state persists with probability $\lambda$ and is otherwise redrawn independently. This mixture defines a retrospective sensitivity analysis. The development comparison used only the two endpoints. The associated moments are
\[
 b=v_s^\top v_t/5,\quad v=\|v_s\|^2/5,\quad
 \operatorname{Cov}(X,Y)=\lambda b,\quad
 \operatorname{Var}(X)=v+2(1+v)/m.
\]
Both variables have mean one. The identities follow from $\E[gg^\top]=I/5$ and the conditional variance $2(1+g^\top v_s)^2$ of a squared Gaussian reading. The expected net reduction in squared loss from forecasting $1+k(X-1)$ instead of one is
\[
 2k\lambda b-k^2(v+D/m)-cm,\qquad D=2(1+v).
\]
Completing the square yields the coefficient $k^*=\lambda b/(v+D/m)$ and maximized net gain $\lambda^2 b^2m/(vm+D)-cm$. For $v>0$, the gross gain has a nonnegative, decreasing derivative with respect to the exposure count. The optimal integer count follows by comparing the integers on either side of $(|\lambda b|\sqrt{D/c}-D)/v$ after clipping to $[0,32]$. If $v=0$, abstention is optimal. Freezing the coefficient at its value for $\lambda=1$ replaces the gross gain factor $\lambda^2$ by $2\lambda-1$.

When the coordinate route predicts its own future readings, $b=v=(1.92/3.16)^2/5$. At a price of $5/4096$ per exposure, a positive net gain requires persistence above 0.70529. Under full persistence the optimal count is 13 and the expected net gain is 0.006937. At persistence one half, abstention is optimal. This example quantifies the cost of misspecification. It provides no evidence that a learner detected the change.

The compulsory control optimizes the route for 32 exposures. The optional policy searches over 1,680 routes for a fixed layout. Both policies make all choices before observing the readings. Figure~\ref{fig:paid} reports means $\pm2.012$ paired standard errors across 48 blocks, without adjustment. The cost calculation excludes computation and validation of stationarity.

\supp{Optimal decisions with costly observations}\label{supp:28}\label{price}
We score the second pupil in the four-row model of Appendix~\ref{votes}. Only vote 2 or 3 is informative, at the same position in both rounds. The other votes are fair. The teacher chooses one odd Boolean rule $g$ for all rows after any pilot reads. Writing is direct, without validation labels. Here $k$ denotes the historical stopping boundary. For independent uniform signs $X$, let $a_j=\E[g(X)X_j]$. When position $j$ is informative, the density of the vote vector relative to the uniform law for target sign $s$ is $1+sX_j/2$. Since the proposal function is odd, its mean is $sa_j/2$. The mean pupil table is therefore $a_j/2$ times the majority function. Enumeration gives a correlation of $1/2$ between the majority and each vote. Expected service is $1/2+a_j/8$ for the first pupil and $1/2+a_j/32$ for the second. At posterior probability $q$ that position 2 is informative, the maximum weighted correlation is
\[
 \E|qX_2+(1-q)X_3|=\max(q,1-q).
\]
Selecting the more likely position attains this bound. Under equal prior probabilities, a fixed vote yields expected service $33/64$.

\note{One service} Before each deployment the learner may purchase individual fields of a fresh pilot $(Z_2,Z_3,Y)$. The informative position $L$ is equally likely to be either position. Conditional on $L$ and a fair direction, the informative sign and the label independently agree with that direction with probability $3/4$. The other sign is fair. The probability of a pilot outcome is therefore $P_j(z)=(4+z_j y)/32$ for $L=j$. At deployment the informative teaching position coincides with the pilot position $L$ with probability $\rho$ and switches otherwise. The two policies incur the same teaching costs, which cancel in the comparison.

Reading one vote and the label gives an expected absolute displacement of the posterior probability for $L$ from $1/2$ of $1/16$. Reading all fields gives displacements of zero and $1/8$ with equal probabilities. A single field has no decision value. Global sign symmetry implies that the expected gain from full information is the same conditional on every possible first reading. Any continuation requires at least a second reading, and the two-field policy attains the full-information bound. In units of $1/4096$, the optimal net gain when abstention is allowed is
\[
 h(2\rho-1)=(8|2\rho-1|-2)_+.
\]
Equality of the two policies' gross gains holds for this decision problem. The third field can still alter the posterior.

\subsection{Batches and exact likelihoods}
The common hidden law $H$ takes the values $+1$ (keep) and $-1$ (flip) with equal probability. The quantity $2\rho-1$ is then the posterior mean of $H$. Before any services begin, the learner can acquire historical pairs that are conditionally independent given $H$. Each pair consists of two pilots with independent directions. The second pilot retains the first pilot's informative position under the keep law and switches positions under the flip law. At deployment, fresh pilot positions are independent and uniform. Deployment supplies no feedback about $H$ from votes, pupil tables or scores. There is an optimal policy that abstains at ties and purchases pilot information only when the posterior odds exceed $5/3$ or fall below $3/5$.

For pilot triples $x,y$, the pair probability is the average of $P_j(x)P_{j'}(y)$ over $j=2,3$, with $j'$ determined by the hidden law. The likelihood ratio of keep to flip is $(17/15)^D$ with $D=+1,0,-1$. If the votes agree in either pilot, the pair is uninformative. Otherwise the two labels favor either the same position or opposite positions. Summing the 64 outcome probabilities over the three classes gives masses $(17,96,15)/128$ under the keep law and the reverse order under the flip law.

A selective reading policy first purchases both votes from the first pilot. If they agree, the policy stops reading the pair. Otherwise it purchases both votes from the second pilot and again stops on agreement. It purchases both labels only if the votes disagree in each pilot. This policy recovers the full likelihood ratio at costs $2,4,6$ with respective probabilities $1/2,1/4,1/4$ under either law. The expected cost is $7/2$.

For a fixed batch of $n$ pairs, let $A_d$ denote the coefficient of $z^{n+d}$ in $(15+96z+17z^2)^n$. Integrating $h$ against the mixture of the two laws gives the expected gain per service in price units and the total surplus in service units, respectively,
\[
 G_n=\frac{\sum_d(4|A_d-A_{-d}|-A_d-A_{-d})_+}{128^n},
 \qquad \frac{T G_n-cn}{4096}.
\]
For the two expected costs per pair $c=6,7/2$, the minima of $cn/G_n$ over positive gains are approximately $1047.95669$ and $611.30807$, both at $n=161$. We evaluate successive powers of the polynomial through $n=1049$. At $T=612$, the selective surpluses for $n=1048,1049$ are $-0.353542$ and $-0.354137$, respectively. For $n\ge1050$, we have $6n>6\cdot1048$ and $7n/2>6\cdot612$, whereas $G_n\le6$. At the first profitable integer horizon for each design, strictly positive surplus is therefore confined to $n=159$ through $163$ for complete reading and $150$ through $174$ for selective reading.

\subsection{A sharp bound for partial and interleaved records}
\begin{theorem}\label{sharp}
Suppose an unlimited number of historical pairs is available. Each field may be read once at a cost of one unit. A policy may switch between pairs, resume a partially read pair or stop, provided the expected number of reads is finite. For integer $T\ge0$, the maximal expected surplus in price units is
\[
 \max_{k\in\mathbb Z_{\ge0}}\{T h(m_k)-224 k m_k\},\qquad
 m_k=\frac{17^k-15^k}{17^k+15^k}.
\]
\end{theorem}
\noindent\textbf{Proof, part 1. A cost bound for a single pair.}
For each partial assignment $x$ of the six fields, let $p_\pm(x)$ denote the total probability of its completions under the respective laws. For either true law $b$, consider the unnormalized recursion
\[
 F_b(x)=\max\left\{112|p_+(x)-p_-(x)|,\
 \max_{j\ \mathrm{unread}}\left[\sum_{s=\pm1}F_b(x,j=s)-p_b(x)\right]\right\}.
\]
When no unread field remains, only the stopping term applies. The recursion evaluates the sum of leaf rewards minus the expected number of reads under $b$ by backward induction. The calculation admits an integer certificate with common denominator 2048. For each complete assignment, the numerator is the sum over the two possible initial positions of the product of the two factors $4+z_j y$. Summing over completions gives the masses for partial assignments in decreasing order of the number of observed fields. Evaluating the maximum at each of the $3^6$ states gives the following continuation values at the empty assignment for either true law, in field order and in units of one read,
\[
 (0,0,-7/16,\ 0,0,-7/16).
\]
The stopping value is zero. Consequently, for every decision tree on a single pair with transcript laws $Q_\pm$, the expected number of reads under \emph{each} law is at least $224\TV(Q_+,Q_-)$. Full likelihood recovery has total variation distance $1/64$, so the selective policy attains the lower bound of $7/2$ reads. The recursion requires only the $3^6$ partial assignments to verify this bound exactly.

To extend the inequality to policies that switch freely between pairs, we must determine when a partial record incurs an information cost. Counting only completed records would omit the effect of selective abandonment.

\subsection{Why interleaving cannot evade the price}
\noindent\textbf{Part 2. Sequential simulation of partial records.}
Under either law, a complete pair is informative with probability $1/4$. Conditional on this event, the sign $S=D$ satisfies
$\PP(S=+1\mid H=b)=(1+b/16)/2$. Within each of the three classes indexed by $D$, the conditional distribution of the complete record is the same under both laws. Randomized response can simulate interactive binary experiments with bounded likelihood ratios \cite{stopSim}. The present argument also requires a precise account of the cost of partial observations.

A prefix is neutral if $p_+=p_-$. Under the midpoint law, the two informative classes then have equal mass within that prefix. At a nonneutral prefix all informative completions have the same sign. Indeed, evidence requires the label and at least one vote from each pilot. Given those fields, disagreement fixes each pilot's preferred position, while agreement can only erase information. A binary split of a neutral prefix therefore yields either two neutral children or two children biased in opposite directions.

Until the first biased split, the simulator draws each requested bit according to its common probability under the two laws. At that split it draws an indicator of informativeness using the midpoint conditional probability. Balance at the parent makes this probability the same under both laws. For an informative record the simulator consumes one fresh sign from a shared stream of signs that are independent and identically distributed conditional on $H$. Otherwise it selects class zero. It samples a compatible completion within the selected class, stores it and reveals only the requested bits. This procedure reproduces the original transcript law exactly.

For a fixed local tree, the probability of consuming a sign equals the sum of the midpoint masses of informative completions over its nonneutral leaves. Any neutral leaf reached after a biased split contains only erasures. At a nonneutral leaf the informative mass is $8|p_+-p_-|$. Balance at the first biased split along each path makes the total probability the same under either law. The probability of consuming a sign is therefore $16\TV(Q_+,Q_-)$. By Part 1 the expected cost is at least 14 reads per consumed sign.

Conditioning on the true law, the independent complete records of all other pairs and the strategy's random draws induces a deterministic local tree for the remaining pair. This tree includes the possibility of abandonment. A sign is consumed precisely when the tree reaches a biased split on an informative record. Taking expectations and summing over pairs is justified by nonnegativity. For a total of $C$ reads and $N$ consumed signs, we obtain $\E C\ge14\E N$. The conditioning uses the original independent records before the revealed signs are enumerated.

\subsection{Optimal stopping and attainment}
\noindent\textbf{Part 3. An upper bound from an augmented transcript.}
Suppose the analyst observes every consumed sign and all independent auxiliary random draws used by the simulator and the strategy. The actual transcript is a function of this augmented record. In the order of sign consumption, $N$ is a stopping time with the auxiliary draws available, since the decision to request a sign precedes its realization. Writing $d=\sum_{i=1}^N S_i$, we obtain the stopped likelihood ratio $(17/15)^d$ and posterior mean $m_d$. Conditional on $H$, the increments are bounded and the expected value of $N$ is finite. It follows that
\[
 \E[d\,m_d]=\E[dH]=\E N/16.
\]
The first equality follows by conditioning on the augmented record. For the second, expand the stopped sum using the indicators $\one\{N\ge i\}$, each measurable before sign $i$ is drawn. The analyst with the augmented record can reproduce every decision available under the original transcript. Subtracting actual fees therefore bounds the original expected surplus from above by
\[
 \E[T h(m_d)-224d m_d]\le\max_{k\ge0}\{T h(m_k)-224 k m_k\}
\]
where the maximum is over integer $k$ and the inequality follows by symmetry. The bound includes any consumed signs that the original decision did not require.

\noindent\textbf{Part 4. Attainment.}
The selective policy reads successive pairs until the signed sum first reaches $k$ or $-k$, then applies the optimal pilot decision. For $k=0$ it abstains. Otherwise, in each block of $2k$ signs there is a positive probability of reaching a boundary, so the expected stopping time is finite. Unit increments preclude overshoot. Conditional on the past, the expected cost per pair is $7/2$ and the probability of an informative pair is $1/4$. The observed transcript determines $d$, and $\E C=14\E N=224k m_k$. The policy thus attains the bound. \hfill$\square$

For $k>T/28$ the objective cannot be positive. Exact maximization gives zero at $T=487$. At $T=488$ the optimum occurs at $k=8$, with 829.03335 expected historical reads and a total surplus of $320443843/1220946952448$ in service units. Monotonicity rules out a strictly positive surplus at any shorter horizon. The result does not cover delayed charges, feedback during service, a hard cap on reads or an unknown observation channel.

\supp{Reproducibility, limitations and disclosures}\label{supp:29}

\note{Scope of the evidence} All experiments use synthetic environments. The designers specify which actions are available, and the agents receive external feedback. Even when the correct class is unknown, subsequent observations provide a test of a prediction. The fees model trade-offs within each task. They do not measure actual computing time or the economic value of a discovery.

\note{Experimental contrasts} In Study O the independent unit is the training block. Repeated evaluations within a block share fitted components. The prespecified comparison estimates the effect of allowing the first teacher to retain its edits. The full and restricted writers were compared on $S$ and $T$ in the prespecified secondary family. Applying all four margins to the restricted writer versus cold and analyzing the loss of information in the archive were retrospective. The results support a finite teaching effect. They leave unresolved whether a learner can autonomously invent a better improvement mechanism or sustain recursive self-improvement.

\note{Verification of the mathematical results} The finite constructions specify the laws and interventions required to check the derivations. Reconstructing the archive analysis requires computing terminal gains over matched baselines before discarding any links. Appendix~\ref{ordered} gives the interval certificate, and Appendix~\ref{links} derives the matching bounds for each information set. The four parts of the proof in Appendix~\ref{price} establish the stopping rule under explicit assumptions about costs and access to observations.

\note{Data and code availability} The companion repository \href{https://github.com/Orchardum/rsi-eval}{\texttt{Orchardum/rsi-eval}} provides 48 matched block summaries for Study O, adverse outcome counts, summaries of all 18 secondary tests and scripts for the statistical comparisons, matching bounds, forecast example and stopping calculations. Figure scripts use reported summaries for secondary studies. The package supports these analyses without rerunning training. It excludes fitted models, individual trajectories and the full archives of other studies. Matched outcomes for the scoring-weight interventions in Study M were unavailable.

\note{Author contribution and use of AI} William Xu formulated the motivating question, set the research direction and specified distinctions among forms of self-improvement. AI assistants contributed substantially to experiment design, implementation, mathematical arguments, literature review, statistical checks, interpretation, figure preparation and writing. AI assistants also contributed to internal critical review. These checks do not constitute independent external replication or peer review.

\clearpage
\makeatletter\def\toclevel@section{1}\makeatother
\pdfbookmark[1]{References}{references}
\renewcommand\refname{References}
\begingroup\fontsize{10bp}{13.4bp}\selectfont\setlength{\parskip}{0pt}

\endgroup
\end{document}